\PassOptionsToPackage{table}{xcolor}
\documentclass[10pt,twocolumn,letterpaper]{article}

\usepackage[pagenumbers]{cvpr}

\usepackage{amsthm,mathtools,bm}
\usepackage{multirow}
\usepackage{array}
\usepackage{tabularx}
\usepackage{algorithm}
\usepackage{algpseudocode}
\usepackage{pifont}
\usepackage{needspace}
\usepackage{stfloats}

\newcommand{\ours}{SEER\xspace}

\definecolor{nvg}{HTML}{85B737}
\definecolor{nvrow}{HTML}{E7F1D7}
\definecolor{mkred}{HTML}{D64545}
\definecolor{mkorange}{HTML}{2F80ED}
\definecolor{trband}{HTML}{F3F3F3}\definecolor{trbtx}{HTML}{4D4D4D}

\definecolor{hostf}{HTML}{C3D6F2}\definecolor{hostl}{HTML}{24539B}
\definecolor{lattf}{HTML}{BFE6CF}\definecolor{lattl}{HTML}{1E6E47}
\definecolor{learnf}{HTML}{F6E3BF}\definecolor{learnl}{HTML}{8A5A00}
\definecolor{certf}{HTML}{E2D6F0}\definecolor{certl}{HTML}{5B3A8C}
\definecolor{algnote}{HTML}{2E7D5B}

\definecolor{keybg}{gray}{0.92}

\definecolor{mkgreen}{HTML}{2E9E44}\definecolor{mkredx}{HTML}{D62828}\definecolor{mkblue}{HTML}{2F6FD6}\definecolor{oursband}{HTML}{E4EEFB}\definecolor{gainband}{HTML}{E4EEFB}
\newcommand{\mkyes}{\textcolor{mkgreen}{\ding{51}}}
\newcommand{\mkno}{\textcolor{mkredx}{\ding{55}}}
\newcommand{\mkpart}{\textcolor{mkblue}{\ding{55}}}

\newcommand{\num}[1]{#1}

\newtheorem{theorem}{Theorem}
\newtheorem{proposition}[theorem]{Proposition}
\newtheorem{lemma}[theorem]{Lemma}
\newtheorem{corollary}[theorem]{Corollary}
\theoremstyle{definition}

\theoremstyle{remark}

\usepackage[most]{tcolorbox}
\tcbset{telabox/.style={enhanced,colback=nvrow!45,colframe=nvg,boxrule=0.5pt,arc=1pt,
  left=3pt,right=3pt,top=2pt,bottom=2pt,before skip=4pt plus 1pt,after skip=4pt plus 1pt}}

\newcommand{\E}{\mathbb{E}}

\newcommand{\NIS}{\mathrm{NIS}}

\newcommand{\sbest}[1]{\underline{#1}}

\renewcommand{\topfraction}{0.9}\renewcommand{\dbltopfraction}{0.9}\renewcommand{\textfraction}{0.08}
\definecolor{ourrow}{HTML}{DCE9F8}
\definecolor{algest}{HTML}{6E58A0}\definecolor{algtrig}{HTML}{3F6E9E}\definecolor{algmem}{HTML}{4F7F3E}\definecolor{algsafe}{HTML}{A8771A}

\usepackage{placeins}
\usepackage[scaled=0.9]{helvet}
\tcbuselibrary{skins}
\newtcolorbox{promptbox}[2]{enhanced,breakable=false,colback=#1!3!white,colframe=#1!75!black,boxrule=0.7pt,arc=4pt,
  left=5pt,right=5pt,top=3pt,bottom=4pt,toptitle=2pt,bottomtitle=2pt,
  colbacktitle=#1!80!black,coltitle=white,fonttitle=\sffamily\bfseries\footnotesize\raggedright,title={#2},
  fontupper=\sffamily\scriptsize\linespread{1.08}\selectfont,before skip=5pt,after skip=5pt}
\newcommand{\role}[2]{\noindent\colorbox{#1!18!white}{\textcolor{#1!80!black}{\sffamily\bfseries\tiny\strut #2}}\hspace{0.3em}}
\newcommand{\slot}[2]{\textcolor{#1!80!black}{\itshape$\langle$#2$\rangle$}}
\newcommand{\imgchip}{\fcolorbox{black!45}{black!4}{\tiny\sffamily\strut image}}

\definecolor{cvprblue}{rgb}{0.21,0.49,0.74}
\usepackage[pagebackref,breaklinks,colorlinks,allcolors=cvprblue]{hyperref}

\def\confName{CVPR}
\def\confYear{2027}

\title{SEER: State-Estimated Event-Triggered Replanning for Frozen Robot Foundation Models}

\author{Jiaqian Zhu\textsuperscript{1,*}\qquad Yang Zhang\textsuperscript{2,\dag}\\
\textsuperscript{1}Independent Researcher\qquad \textsuperscript{2}University of North Texas\\
{\tt\small jiaqianzhu915@gmail.com}\qquad {\tt\small Yang.Zhang@unt.edu}\\
{\small\textsuperscript{*}Project leader\qquad \textsuperscript{\dag}Corresponding author}}

\newcommand{\best}[1]{\textbf{#1}}

\begin{document}
\twocolumn[{%
\renewcommand\twocolumn[1][]{#1}%
\maketitle
\begin{center}
\vspace{-22pt}
\includegraphics[width=\textwidth]{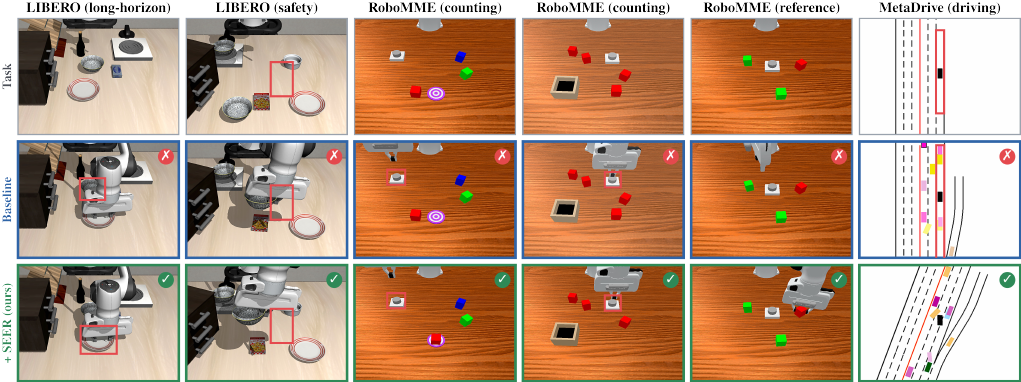}
\vspace{-14pt}
\captionof{figure}{\textbf{\ours lets the physical state of the scene decide when frozen robot foundation models are queried.} With the same frozen models, the baseline (blue) switches subgoals too early, enters a keep-out region, ends counting tasks early and drives in a closed lane. \ours (green) completes every task without training. Red boxes mark the object, region or lane that decides the outcome.}
\label{fig:teaser}
\vspace{6pt}
\end{center}
}]

\begin{abstract}
Robot foundation models, such as vision-language planners and vision-language-action (VLA) policies, are increasingly deployed on robots without further training. Building upon these models, hierarchical systems decompose a long-horizon instruction into subgoals with the planner and execute each subgoal with the policy. However, these systems query the planner at a fixed interval, and this periodic replanning is both wasteful and unreliable. In our analysis, \num{98.8}\% of the planner inferences repeat the current subgoal, and 74\% of the subgoal switches happen before the subgoal is completed. By contrast, the physical state of the scene changes only when the robot makes progress, and a subgoal is completed exactly when its goal predicate over the object states holds. In light of these observations, we propose \textbf{\ours}, a training-free \textbf{S}tate-\textbf{E}stimated \textbf{E}vent-triggered \textbf{R}eplanning framework that lets the physical state decide when the frozen models are queried. \ours is composed of three components built on one Kalman-filter estimate of the object states: (1) an event trigger that queries the planner only when a goal predicate changes or the observed motion deviates from the prediction, (2) an episodic memory that records the predicate changes, and (3) a safety filter that checks every action chunk against constraints added at runtime. To ensure the reliability of \ours, we further confine subgoal transitions to events confirmed by the planner, and calibrate the safety margin with conformal prediction. These constraints bound the false discovery rate of predicate-triggered transitions and the violation rate of the safety filter. Experiments across three benchmarks, three planners and six policies demonstrate that \ours nearly doubles success on long-horizon and memory tasks, never enters a keep-out region added at runtime, and further cuts planner inferences by 5 to 11$\times$ on every benchmark.
\end{abstract}

\section{Introduction}
\label{sec:intro}

Robot foundation models, such as vision-language planners and vision-language-action (VLA) policies, have achieved remarkable progress in mapping camera images and language instructions to robot actions \citep{black2024pi0, pi2025pi05, bjorck2025gr00t}. This progress has enabled hierarchical systems for long-horizon tasks, in which a vision-language planner decomposes the instruction into subgoals and a VLA policy executes each subgoal \citep{shi2025hirobot, han2025robocerebra}. Since both models remain frozen at deployment, such a system must determine when to query the planner, what the planner retains and which actions the policy executes. Existing systems make these decisions either with a clock or within the models. (1) \emph{Clock-based decisions} follow a fixed schedule. Hi Robot reruns its high-level policy when one second has elapsed or when the user intervenes \citep{shi2025hirobot}, RoboCerebra periodically checks recent observations \citep{han2025robocerebra}, and action chunking executes a fixed number of actions per inference \citep{zhao2023act, chi2023diffusionpolicy}. Since a clock is unaware of subgoal completion, the planner is queried even when the scene is unchanged, and subgoals are switched prematurely, as shown by the baseline in Figure~\ref{fig:teaser}. (2) \emph{Model-internal decisions} require training. Learned triggers infer subgoal transitions from images or model outputs with a trained module \citep{wu2026streamvla, xu2026bcp}, and memory is stored inside the model \citep{shi2026memoryvla, li2026lingbotva}. A new constraint reaches the policy only through the instruction, where $\pi_{0.5}$ still enters a stated keep-out region in 49 of 50 episodes (Table~\ref{tab:keepout}). Consequently, none of these systems bases its decisions on the physical state of the scene, which determines whether a subgoal is completed.

\begin{table}[t]
\centering\footnotesize
\setlength{\tabcolsep}{3.2pt}
\renewcommand{\arraystretch}{0.98}
\caption{\textbf{Comparison of \ours with related methods.} \mkyes\ = supported, \mkpart\ = partly supported, \mkno\ = not supported, as described in each paper. The groups (A) to (C) follow the three parts of \ours in Figure~\ref{fig:method}. \emph{Type}: hierarchical system, policy or control method.}
\label{tab:related}
\vspace{-8pt}
\resizebox{\columnwidth}{!}{%
\begin{tabular}{@{}l c cc c c cc@{}}
\toprule
 & & \multicolumn{2}{c}{\textbf{(A) Replanning}} & \textbf{\shortstack{(B) Episodic\\memory}} & \textbf{\shortstack{(C) Safety\\filter}} & \multicolumn{2}{c}{\textbf{General}} \\
\cmidrule(lr){3-4}\cmidrule(lr){5-5}\cmidrule(lr){6-6}\cmidrule(l){7-8}
\textbf{Method} & \textbf{Type} & \shortstack{Event\\trigger} & \shortstack{Success\\detection} & \shortstack{Bounded\\memory} & \shortstack{Runtime\\constraints} & \shortstack{Training-\\free} & \shortstack{Theoretical\\guarantee} \\
\midrule
Hi Robot \citep{shi2025hirobot} & Hierarchical & \mkpart & \mkno & \mkno & \mkpart & \mkno & \mkno \\
RoboCerebra \citep{han2025robocerebra} & Hierarchical & \mkno & \mkyes & \mkpart & \mkno & \mkpart & \mkno \\
StreamVLA \citep{wu2026streamvla} & Hierarchical & \mkyes & \mkyes & \mkno & \mkno & \mkno & \mkno \\
BCP \citep{xu2026bcp} & Policy & \mkpart & \mkno & \mkno & \mkno & \mkno & \mkno \\
VLA-Cache \citep{xu2025vlacache} & Policy & \mkno & \mkno & \mkno & \mkno & \mkyes & \mkno \\
MemoryVLA \citep{shi2026memoryvla} & Policy & \mkno & \mkno & \mkyes & \mkno & \mkno & \mkno \\
AEGIS \citep{hu2025vlsa} & Policy & \mkno & \mkno & \mkno & \mkpart & \mkyes & \mkyes \\
Event-triggered control \citep{tabuada2007event} & Control & \mkyes & \mkno & \mkno & \mkno & \mkyes & \mkyes \\
Safety filters \citep{hsu2024safetyfilter} & Control & \mkno & \mkno & \mkno & \mkyes & \mkyes & \mkyes \\
\midrule
\rowcolor{oursband}\textbf{\ours (ours)} & \textbf{Hierarchical} & \mkyes & \mkyes & \mkyes & \mkyes & \mkyes & \mkyes \\
\bottomrule
\end{tabular}}
\vspace{-3pt}
\end{table}

We argue that a frozen model needs to be queried only when the physical state of the scene changes. From this perspective, we empirically analyze periodic replanning with a frozen Qwen3-VL-8B planner and a frozen $\pi_{0.5}$ policy on LIBERO task chains (\S\ref{sec:analysis}). Our analysis reveals two key phenomena: (1) \num{98.8}\% of the planner inferences repeat the current subgoal, and (2) 241 of the 326 success detections of the planner are false positives, while a goal predicate computed from an estimate of the object states detects subgoal completion with a median delay of \num{3} steps. These findings indicate that the physical state, not a clock, should decide when the planner is queried.

\begin{figure*}[t]
\centering
\includegraphics[width=\textwidth]{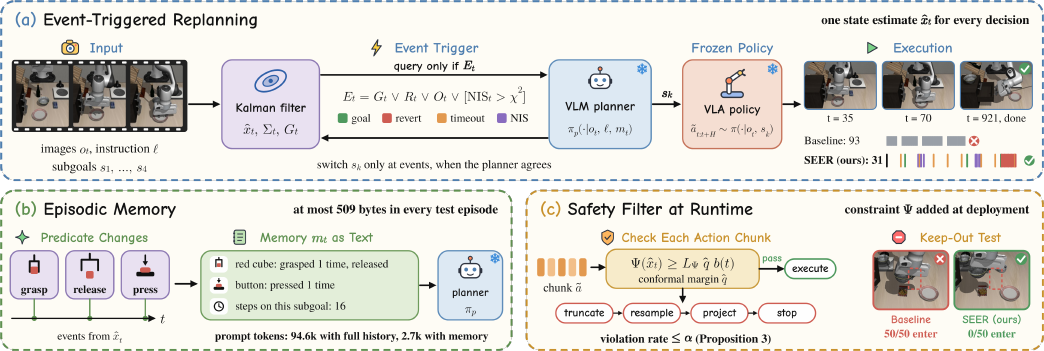}
\vspace{-10pt}
\caption{\textbf{Framework of \ours.} Given camera images and the subgoals of an instruction, a Kalman filter estimates the object states $\hat x_t$ and evaluates the goal predicate $G_t$ of the current subgoal. (a) The event trigger $E_t$ fires when a goal is reached or reverted, a timeout expires, or the NIS test detects unexpected motion, and only then is the frozen VLM planner queried. A subgoal transition happens only at an event and only when the planner confirms it. (b) Every predicate change, such as a grasp, a release or a button press, is written to a short text memory $m_t$ that the planner reads instead of the full history. (c) Each action chunk of the frozen VLA policy is executed only if its predicted path keeps the margin of Eq.~\eqref{eq:margin} to a constraint added at runtime, and is otherwise truncated, resampled, projected or stopped.}
\label{fig:method}
\vspace{-3pt}
\end{figure*}

In light of these observations, we propose \textbf{\ours}, a training-free \textbf{S}tate-\textbf{E}stimated \textbf{E}vent-triggered \textbf{R}eplanning framework, as shown in Figure~\ref{fig:method}. Specifically, \ours works in three steps. First, a Kalman filter estimates the object states, from which the goal predicate of each subgoal is computed. Second, an event trigger queries the planner only when a goal predicate changes or the observed motion deviates from the prediction, and the predicate changes form an episodic memory. Third, a safety filter checks every action chunk against constraints added at runtime before execution. To ensure the reliability of \ours, a subgoal transition happens only at an event confirmed by the planner, and the safety margin is calibrated with conformal prediction. Extensive experiments demonstrate that \ours raises the success rate from \num{11.0}\% to \num{21.5}\% on LIBERO task chains and from \num{7.2}\% to \num{15.8}\% on RoboMME. The average completed length of CALVIN further rises from \num{0.36} to \num{1.46}, while planner inferences are reduced by \num{5.4} to \num{11}$\times$ across all benchmarks. Our contributions are summarized as follows:
\begin{itemize}[leftmargin=*,nosep,topsep=2pt]
\item We reveal two key phenomena of periodic replanning: most planner inferences are redundant, and most subgoal switches are premature.
\item We propose \ours, a training-free framework in which one estimate of the physical state drives an event trigger, an episodic memory and a safety filter. We further bound its value loss, the false discovery rate of its predicate-triggered subgoal transitions and the violation rate of its safety filter (Theorem~\ref{thm:gating}, Propositions~\ref{prop:premature} and~\ref{prop:verify}).
\item Extensive evaluations on three benchmarks, three planners, six policies, a humanoid and a driving agent show that \ours raises success with 5 to 11$\times$ fewer planner inferences and confirm the last two bounds empirically.
\end{itemize}

\section{Related Work}
\label{sec:related}

\noindent\textbf{Replanning in hierarchical robot systems.}\hspace{0.5em}
Vision-language-action models (VLAs) map camera images and a language instruction to a chunk of actions \citep{black2024pi0, pi2025pi05, bjorck2025gr00t, kim2025openvlaoft, shukor2025smolvla}, and policies fine-tuned from video models also predict future video frames \citep{kim2026cosmospolicy, li2026lingbotva}. Beyond the clock-based schedules of Hi Robot and RoboCerebra (Section~\ref{sec:intro}), some systems learn when to replan. StreamVLA generates a completion image of the current subtask and trains a gating module with a binary cross-entropy loss that compares it with the current observation to detect subtask transitions \citep{wu2026streamvla}. BCP keeps the base VLA frozen and trains a continuation head with reinforcement learning that decides whether to continue the current action chunk or replan \citep{xu2026bcp}. Action chunking, real-time chunking and token caching lower the cost of each policy inference without changing when the planner runs \citep{zhao2023act, chi2023diffusionpolicy, black2025rtc, xu2025vlacache, yang2025efficientvla}. In control, event-triggered and self-triggered schemes update the input only when a state-dependent condition is violated \citep{tabuada2007event, anta2010selftriggered}, but they assume a designed controller. \ours computes a training-free trigger from a state estimate for any frozen planner and bounds the loss (Theorem~\ref{thm:gating}).

\noindent\textbf{Memory in robot foundation models.}\hspace{0.5em}
MemoryVLA adds a perceptual and cognitive memory bank of bounded size to the architecture of a VLA and merges similar entries when it is full \citep{shi2026memoryvla}, and LingBot-VA caches the key-value pairs of past video and action tokens \citep{li2026lingbotva}. RoboMME benchmarks memory designs for VLA policies and reports that their benefit depends on the task \citep{dai2026robomme}. In these designs, the memory is part of the model and requires training. \ours stores the memory as a short list of goal-predicate events outside the model, and its size does not grow with the episode length.

\noindent\textbf{Safety filters and runtime constraints.}\hspace{0.5em}
Control barrier functions enforce safety constraints on a nominal controller \citep{ames2019cbf}, and safety filters modify the actions of an arbitrary policy to keep a constraint \citep{hsu2024safetyfilter}. Conformal prediction gives probabilistic guarantees for trajectory forecasts in safe planning \citep{lindemann2023conformal}. AEGIS adds a constraint layer to a VLA without retraining, infers the obstacle from the instruction and the image and evaluates it on SafeLIBERO \citep{hu2025vlsa}. \ours checks the predicted path of each proposed chunk against constraints added at runtime, with a conformal margin computed from the same state estimate (Proposition~\ref{prop:verify}). We compare \ours with these methods in Table~\ref{tab:related}. Each prior method fully supports at most three of the six properties, and only \ours supports all six.

\section{Method}
\label{sec:method}
\setlength{\abovedisplayskip}{2pt plus 1pt minus 1pt}\setlength{\belowdisplayskip}{2pt plus 1pt minus 1pt}
\setlength{\abovedisplayshortskip}{0pt plus 1pt}\setlength{\belowdisplayshortskip}{1.5pt plus 1pt minus 0.5pt}

\subsection{Problem Formulation}
\label{sec:prelim}
We consider a hierarchical system that consists of a frozen planner $\pi_{\rm p}$ and a frozen policy $\pi$. At step $t$, the planner maps the observation $o_t$ and the instruction $\ell$ to a subgoal $s_k=\pi_{\rm p}(o_t,\ell)$, and the policy maps $o_t$ and $s_k$ to a chunk of actions $a_{t:t+N_c}=\pi(o_t,s_k)$. A \emph{schedule} determines at every step which model performs an inference. Existing systems adopt a periodic schedule, in which the planner is queried every $N$ steps and the policy after every chunk. Our goal is to derive this schedule from the physical state, using only the inputs and outputs of the frozen models.

\subsection{Failure Analysis of Periodic Replanning}
\label{sec:analysis}
\begin{figure}[t]
\centering
\includegraphics[width=\columnwidth]{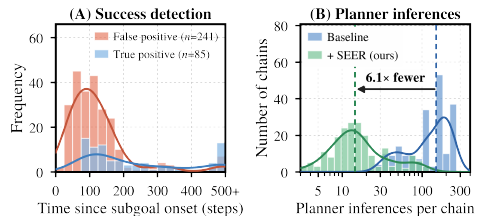}
\vspace{-16pt}
\caption{\textbf{Periodic replanning queries the planner often and switches subgoals too early.} Frozen Qwen3-VL-8B planner and $\pi_{0.5}$ on 200 LIBERO test chains. (A) 241 of the 326 success detections of the baseline planner are false positives, most of them within the first 200 steps of a subgoal. (B) \ours queries the planner 6.1$\times$ less often than the baseline.}
\label{fig:q1fail}
\vspace{-3pt}
\end{figure}
We first analyze periodic replanning with a frozen Qwen3-VL-8B planner and a frozen $\pi_{0.5}$ policy on 200 LIBERO chains of $K$ tasks, where the planner is queried after every chunk. As shown in Figure~\ref{fig:q1fail}, periodic replanning fails in two ways. First, \num{98.8}\% of the \num{27744} planner inferences return the subgoal already in use, indicating that most queries are redundant. Second, 241 of the 326 success detections are false positives, since vision-language models tend to report success when the visual evidence is ambiguous \citep{navasardyan2026failbench}. Consequently, the next subgoal is issued prematurely in \num{52.9}\% of the chains with $K=2$ and \num{69.7}\% of those with $K=4$, and only \num{1} of the \num{132} chains with $K\ge3$ succeeds. By contrast, a goal predicate computed from the estimated object states detects completion after a median delay of \num{3} steps and holds prematurely for \num{12.1}\% of the subgoals. More details are provided in supplementary Sec.~\ref{app:protocol}.

\subsection{Event-Triggered Replanning}
\label{sec:tela}

\begin{table*}[t]
\centering
\caption{\textbf{Main results on paired test episodes.} Column groups follow the three parts of \ours. LIBERO and RoboMME: success rate (\%). CALVIN: average completed length (Len.) and success rate after 1 and 3 tasks. Inf.: planner inferences per episode. LIBERO + keep-out: success without an entry and chains with an entry (\%) on the 75 of 100 LIBERO chains that receive a keep-out box at runtime. \textbf{Bold} and \underline{underlined}: best and second-best per planner on the full test sets. Shaded: change over the baseline.}
\label{tab:main}
\vspace{-6pt}
\setlength{\tabcolsep}{3.0pt}\renewcommand{\arraystretch}{1.05}
\resizebox{\textwidth}{!}{%
\begin{tabular}{l ccccc cccc cccc cc}
\toprule
 & \multicolumn{9}{c}{\textbf{(A) Long-horizon manipulation}} & \multicolumn{4}{c}{\textbf{(B) Task memory}} & \multicolumn{2}{c}{\textbf{(C) Runtime safety}} \\
\cmidrule(lr){2-10}\cmidrule(lr){11-14}\cmidrule(lr){15-16}
 & \multicolumn{5}{c}{LIBERO chains} & \multicolumn{4}{c}{CALVIN ABC$\to$D} & \multicolumn{4}{c}{RoboMME} & \multicolumn{2}{c}{LIBERO + keep-out} \\
\cmidrule(lr){2-6}\cmidrule(lr){7-10}\cmidrule(lr){11-14}\cmidrule(lr){15-16}
\textbf{Method} & $K{=}2$\,$\uparrow$ & $K{=}3$\,$\uparrow$ & $K{=}4$\,$\uparrow$ & All\,$\uparrow$ & Inf.\,$\downarrow$ & Len.\,$\uparrow$ & 1\,$\uparrow$ & 3\,$\uparrow$ & Inf.\,$\downarrow$ & Count\,$\uparrow$ & Ref.\,$\uparrow$ & All\,$\uparrow$ & Inf.\,$\downarrow$ & Succ.\,$\uparrow$ & Entry\,$\downarrow$ \\
\midrule
\multicolumn{16}{c}{\textbf{Qwen3-VL-8B planner}} \\
\midrule
Baseline (every chunk) & 30.9 & 1.5 & 0.0 & 11.0 & 138.7 & 0.36 & 24.5 & \sbest{4.0} & 68.7 & 3.1 & \sbest{13.8} & 7.2 & 37.6 & 9.3 & 25.3 \\
Fixed period ($N{=}6$)$^{\ddagger}$ & 29.4 & 12.1 & 9.1 & 17.0 & 25.2 & \sbest{0.56} & \sbest{35.5} & \sbest{4.0} & \sbest{13.3} & \sbest{13.5} & 11.9 & \sbest{12.3} & \textbf{5.6} & \sbest{12.0} & 17.3 \\
Random trigger$^{\dagger\ddagger\S}$ & 26.5 & 9.1 & 0.0 & 12.0 & 28.9 & 1.09 & 66.0 & 11.0 & 6.1 & 10.0 & 12.5 & 8.8 & 8.2 & \sbest{12.0} & 16.0 \\
Image-change trigger$^{\dagger\ddagger\S}$ & 32.4 & 6.1 & 0.0 & 13.0 & 36.0 & 1.15 & 73.0 & 7.0 & 6.1 & 5.1 & 10.0 & 6.3 & 10.4 & \textbf{14.7} & 20.0 \\
Confidence trigger$^{\dagger\ddagger\S}$ & 29.4 & 6.1 & 0.0 & 12.0 & 159.9 & 0.96 & 53.0 & 11.0 & 85.5 & 0.0 & 12.5 & 5.7 & 40.1 & 10.7 & \sbest{12.0} \\
\textbf{+ \ours (ours)} & \textbf{45.6} & \textbf{13.6} & \textbf{4.5} & \textbf{21.5} & \textbf{22.8} & \textbf{1.46} & \textbf{80.0} & \textbf{16.5} & \textbf{6.2} & \textbf{17.5} & \textbf{20.8} & \textbf{15.8} & \sbest{7.0} & \textbf{14.7} & \textbf{0.0} \\
\rowcolor{gainband}\textit{Change over baseline} & +14.7 & +12.1 & +4.5 & +10.5 & 6.1$\times$ & +1.10 & +55.5 & +12.5 & 11.1$\times$ & +14.4 & +6.9 & +8.6 & 5.4$\times$ & +5.3 & $-$25.3 \\
\midrule
\multicolumn{16}{c}{\textbf{InternVL3.5-8B planner}$^{\dagger\ddagger\S}$} \\
\midrule
Baseline (every chunk) & 0.0 & 0.0 & 0.0 & 0.0 & 175.7 & 0.69 & 56.0 & \textbf{3.0} & 81.9 & 2.5 & 3.8 & 5.7 & 48.1 & 0.0 & 18.7 \\
\textbf{+ \ours (ours)} & \textbf{5.9} & \textbf{3.1} & 0.0 & \textbf{3.1} & \textbf{32.0} & \textbf{0.99} & \textbf{82.0} & 1.0 & \textbf{5.4} & \textbf{15.0} & \textbf{26.9} & \textbf{16.2} & \textbf{8.8} & \textbf{2.7} & \textbf{0.0} \\
\rowcolor{gainband}\textit{Change over baseline} & +5.9 & +3.1 & +0.0 & +3.1 & 5.5$\times$ & +0.30 & +26.0 & $-$2.0 & 15.2$\times$ & +12.5 & +23.1 & +10.5 & 5.5$\times$ & +2.7 & $-$18.7 \\
\bottomrule
\end{tabular}}
\par\vspace{2pt}{\scriptsize\raggedright $^{\dagger\ddagger\S}$\,Evaluated on a subset of the test set (supplementary Sec.~\ref{app:protocol} gives the subsets and their baselines). Inf.\ in the shaded rows: factor of fewer planner inferences.\par}
\vspace{-3pt}
\end{table*}
In light of these observations, we propose \ours. As shown in Figure~\ref{fig:method} and Algorithm~\ref{alg:seer}, its event trigger, episodic memory and safety filter share one state estimate.

\noindent\textbf{State estimation.}\hspace{0.5em}
We maintain the object states $\hat x_t$ with a Kalman filter \citep{kalman1960}, which tracks the position $p_i\in\mathbb R^3$ of every task-relevant object $i$. The measurements are obtained from Grounding DINO \citep{liu2024groundingdino}, SAM~2 \citep{ravi2025sam2} and FoundationPose \citep{wen2024foundationpose}, and the motion model is detailed in supplementary Sec.~\ref{app:belief}. To detect motion that deviates from this model, we compute the normalized innovation squared (NIS) of the innovation $\nu_i$ with covariance $S_i$:
\begin{equation}
\NIS_i=\nu_i^{\top}S_i^{-1}\nu_i
\label{eq:gate}
\end{equation}
When the object moves as predicted, $\NIS_i$ exceeds the quantile $\chi^2_{3,1-\alpha}$ with probability $\alpha$ \citep{barshalom2001}. Furthermore, each subgoal $s_k$ is associated with a goal predicate defined on the estimated positions and derived from the task specification, such as the BDDL goal of LIBERO \citep{liu2023libero}. The indicator $G_t$ denotes that this predicate holds.

\noindent\textbf{Event trigger.}\hspace{0.5em}
Building upon the state estimate, we evaluate the event indicator at every chunk boundary:
\begin{equation}
E_t=G_t\vee R_t\vee O_t\vee\Bigl[\max_{i\in\mathcal R_t}\NIS_i>\chi^2_{3,1-\alpha/m}\Bigr].
\label{eq:event}
\end{equation}
where $R_t$ indicates that the goal predicate of a completed subgoal is violated again, and $O_t$ indicates that no subgoal has been completed within \num{100} steps. The last term applies the NIS test to the $m$ objects in $\mathcal R_t$, and the Bonferroni level $\alpha/m$ bounds its false alarm rate by $\alpha$. Once $E_t$ holds, the planner performs success detection on $s_k$ \citep{du2023successdetectors}, and the subgoal advances to $s_{k+1}$ only upon a positive answer. The policy is queried after $k^\star$ executed actions of a chunk or once $E_t$ holds. Different from event-triggered control \citep{tabuada2007event}, which relies on a designed controller, our trigger is derived from the state estimate and thus applies to any frozen planner. More settings are provided in supplementary Sec.~\ref{app:events}.

\begin{algorithm}[t]
\caption{\ours at control step $t$}
\label{alg:seer}
\footnotesize
\begin{algorithmic}[1]
\Require frozen planner $\pi_{\rm p}$, frozen policy $\pi$, goal predicates, constraint $\Psi$, margin $\hat q$
\State \textcolor{algest}{update $\hat x_t,\Sigma_t$ and $\NIS_i$} \Comment{\textcolor{algest}{state estimate, Eq.~\eqref{eq:gate}}}
\If{$k^\star$ actions of the current chunk are executed}
\If{\textcolor{algtrig}{$E_t$}} \Comment{\textcolor{algtrig}{event trigger, Eq.~\eqref{eq:event}}}
\State \textcolor{algtrig}{ask $\pi_{\rm p}(\cdot\mid o_t,\ell,m_t)$ whether $s_k$ is completed}
\State \textcolor{algtrig}{\textbf{if} yes \textbf{then} $k\gets k+1$}
\EndIf
\State \textcolor{algmem}{append the changed goal predicates to $m_t$} \Comment{\textcolor{algmem}{memory}}
\State $\tilde a_{t:t+H}\gets\pi(o_t,s_k)$ \Comment{new chunk}
\EndIf
\If{\textcolor{algsafe}{$\tilde a_{t:t+H}$ violates Eq.~\eqref{eq:margin}}} \Comment{\textcolor{algsafe}{safety filter}}
\State \textcolor{algsafe}{truncate, else resample, else project, else stop}
\EndIf
\State execute the next action
\end{algorithmic}
\end{algorithm}

\noindent\textbf{Episodic memory.}\hspace{0.5em}
To further retain the task progress that is invisible in the current image, we record every change of a goal predicate, such as a completed repetition, in an episodic memory $m_t$. Different from methods that store memory inside the model \citep{shi2026memoryvla}, our memory is provided to the frozen planner as text, and its size scales with the number of events rather than frames. An example is provided in supplementary Sec.~\ref{app:predicates}.

\noindent\textbf{Safety filter.}\hspace{0.5em}
We further enforce constraints that are specified at runtime. A constraint is expressed as a function $\Psi(\mathbf x)\ge0$ of the state, such as the signed distance between the gripper and a keep-out region. Given the gripper trajectory $\hat{\mathbf x}(t)$ predicted for a proposed chunk and a bound $b(t)$ on its deviation during execution, the chunk is executed only if it satisfies the margin condition
\begin{equation}
\Psi(\hat{\mathbf x}(t))\ \ge\ L_\Psi\,\hat q\,b(t)\quad\text{for all }t\text{ in the chunk},
\label{eq:margin}
\end{equation}
where $L_\Psi$ denotes the Lipschitz constant of $\Psi$ and $\hat q$ a conformal quantile \citep{lindemann2023conformal}. Two deviation profiles are considered. The per-step profile takes the 99th percentile of the deviation at each step with $\hat q=1$, whereas the split-conformal profile scales it by the quantile $\hat q$ of Proposition~\ref{prop:verify}. A violating chunk is truncated or resampled up to $J=2$ times. If no admissible chunk remains, the first action is projected away from the constraint, or the robot arm is halted \citep{hsu2024safetyfilter}. More details are provided in supplementary Sec.~\ref{app:cert}.

\subsection{Theoretical Analysis}
\label{sec:theory}
To further understand \ours, we analyze its value loss, transition reliability and safety guarantee. We assume that the scene is Markov given the actions and that the action value $Q^{\bar\pi}_t$ of the reference system $\bar\pi$ that runs an inference at every step is $L_Q$-Lipschitz in the model output, with the discrete metric on subgoals and the Euclidean metric on chunks. Let $\Delta_t$ denote the distance between the output that an inference at step $t$ would return and the output in use. All proofs are provided in supplementary Sec.~\ref{app:proofs}.
\needspace{4\baselineskip}
\begin{table}[t]
\centering
\setlength{\heavyrulewidth}{1.1pt}\setlength{\lightrulewidth}{0.4pt}\setlength{\cmidrulewidth}{0.4pt}\small
\caption{\textbf{\ours succeeds more often than the baseline on most RoboMME tasks.} Successes out of 40 paired test episodes ($^{*}$39) with Qwen3-VL-8B and $\pi_{0.5}$, higher count in bold.}
\label{tab:robomme}
\vspace{-6pt}
\setlength{\tabcolsep}{4pt}\renewcommand{\arraystretch}{0.92}
\resizebox{\columnwidth}{!}{%
\begin{tabular}{lcc@{\hspace{10pt}}lcc}
\toprule
\textbf{Task} & \textbf{Base} & \textbf{+\ours} & \textbf{Task} & \textbf{Base} & \textbf{+\ours} \\
\midrule
\multicolumn{3}{l}{\textit{Counting}} & \multicolumn{3}{l}{\textit{Reference}} \\
BinFill & 2 & \best{11} & PickHighlight & 6$^{*}$ & \best{8} \\
PickXtimes & 0 & \best{15} & VideoPlaceButton & 5 & \best{13} \\
SwingXtimes & 0 & 0 & VideoPlaceOrder & 11 & 11 \\
StopCube & \best{3} & 2 & VideoRepick & 0 & \best{1} \\
\midrule
\multicolumn{3}{l}{\textit{Permanence}} & \multicolumn{3}{l}{\textit{Imitation}} \\
VideoUnmask & 10 & \best{11} & MoveCube & 0 & \best{16} \\
VideoUnmaskSwap & 7 & 7 & InsertPeg & 0 & \best{1} \\
ButtonUnmask & 0 & \best{4} & PatternLock & 0 & 0 \\
ButtonUnmaskSwap & 0 & 0 & RouteStick & \best{2} & 1 \\
\midrule[0.8pt]
\rowcolor{ourrow}\multicolumn{3}{l}{\textbf{All 16 tasks (640 episodes)}} & & \textbf{46} & \best{101} \\
\bottomrule
\end{tabular}}
\vspace{-3pt}
\end{table}

\begin{theorem}[Value loss]
\label{thm:gating}
Let $\pi_G$ run an inference only when $E_t$ holds. Then
\begin{equation}
V^{\bar\pi}-V^{\pi_G}\ \le\ L_Q\textstyle\sum_{t<T}\E_{\pi_G}\bigl[\mathbf 1[\neg E_t]\,\Delta_t\bigr].
\label{eq:gating}
\end{equation}
\end{theorem}
Theorem~\ref{thm:gating} indicates that skipping an inference that leaves the output unchanged ($\Delta_t=0$) incurs no loss. Hence, the loss is governed by the recall of $E_t$ on the steps with $\Delta_t>0$ (supplementary Cor.~\ref{cor:recall}).
\needspace{4\baselineskip}
\begin{proposition}[False discovery rate]
\label{prop:premature}
Let $\tau$ be the completion step of the current subgoal and $A$ the step of the transition to the next subgoal. (i) If $A$ is independent of the state, $\Pr(A<\tau)$ grows with the duration of the subgoal. (ii) If $A$ is never earlier than the first step at which $G_t$ holds, $\Pr(A<\tau)\le\beta$, the probability that $G_t$ holds before $\tau$.
\end{proposition}
\needspace{4\baselineskip}
\begin{proposition}[Constraint satisfaction]
\label{prop:verify}
If $\hat q$ is the $\lceil(n+1)(1-\alpha)\rceil$-th smallest deviation ratio over $n$ exchangeable calibration rollouts, every chunk that satisfies Eq.~\eqref{eq:margin} keeps $\Psi\ge0$ with probability at least $1-\alpha$.
\end{proposition}

\section{Experiments}
\label{sec:exp}

We conduct extensive experiments on three benchmarks, three planners, six policies and two further embodiments to answer five research questions. \textbf{Q1.} Does event-triggered replanning raise the success rate and lower the planner cost on long-horizon and memory benchmarks (\S\ref{sec:exp-agent})? \textbf{Q2.} Are its subgoal transitions more reliable than those of periodic replanning and other triggers (\S\ref{sec:exp-analysis})? \textbf{Q3.} Does the planner use the episodic memory (\S\ref{sec:exp-mem})? \textbf{Q4.} Does the safety filter keep constraints added at runtime and still complete the task (\S\ref{sec:exp-edit})? \textbf{Q5.} Does \ours transfer to other policies, embodiments and planners (\S\ref{sec:exp-gen})?

\subsection{Experimental Setup}
\label{sec:exp-setup}
\noindent\textbf{Benchmarks and models.}\hspace{0.5em}
We evaluate \ours on LIBERO \citep{liu2023libero}, CALVIN \citep{mees2022calvin}, RoboMME \citep{dai2026robomme} and LIBERO-Plus \citep{fei2026liberoplus}, as summarized in Table~\ref{tab:setup}. Besides $\pi_{0.5}$ \citep{pi2025pi05}, the policies include SmolVLA \citep{shukor2025smolvla}, GR00T N1.7 \citep{bjorck2025gr00t}, Cosmos Policy \citep{kim2026cosmospolicy} and LingBot-VA \citep{li2026lingbotva}. All models are kept frozen, and their checkpoints and prompts are provided in supplementary Sec.~\ref{app:models}.

\begin{table}[t]
\centering
\setlength{\heavyrulewidth}{1.1pt}\setlength{\lightrulewidth}{0.4pt}\setlength{\cmidrulewidth}{0.4pt}
\caption{\textbf{Benchmarks, frozen models and test sets.} Planners: Qwen3-VL-8B (Q-8B), Qwen3-VL-32B (Q-32B), InternVL3.5-8B (I-8B). Single tasks need no planner. Paired: the same test episodes for both methods.}
\label{tab:setup}
\vspace{-6pt}
\setlength{\tabcolsep}{3pt}\renewcommand{\arraystretch}{0.9}
\footnotesize
\resizebox{\columnwidth}{!}{%
\begin{tabular}{@{}llllr@{}}
\toprule
\textbf{Benchmark} & \textbf{Evaluates} & \textbf{Planner} & \textbf{Policy} & \textbf{Test set} \\
\midrule
LIBERO chains, $K{=}2$--4 & long horizon & Q-8B, Q-32B, I-8B & $\pi_{0.5}$ & 200 chains \\
CALVIN ABC$\to$D & long horizon & Q-8B, I-8B & GR-1 & 200 chains \\
RoboMME, 16 tasks & task memory & Q-8B, I-8B & $\pi_{0.5}$ & 640 episodes \\
LIBERO + keep-out & runtime safety & none & $\pi_{0.5}$ & 50 episodes \\
LIBERO chains + box & all parts & Q-8B, I-8B & $\pi_{0.5}$ & 75 chains \\
\midrule
LIBERO single tasks & other policies & none & 4 VLAs & paired \\
LIBERO-Plus & perturbations & none & $\pi_{0.5}$ & 200 episodes \\
RoboCasa GR1 & humanoid & none & GR00T & paired \\
MetaDrive & driving & Q-8B & driving agent & paired \\
\bottomrule
\end{tabular}}
\vspace{-3pt}
\end{table}

\begin{figure*}[t]
\centering
\includegraphics[width=\textwidth]{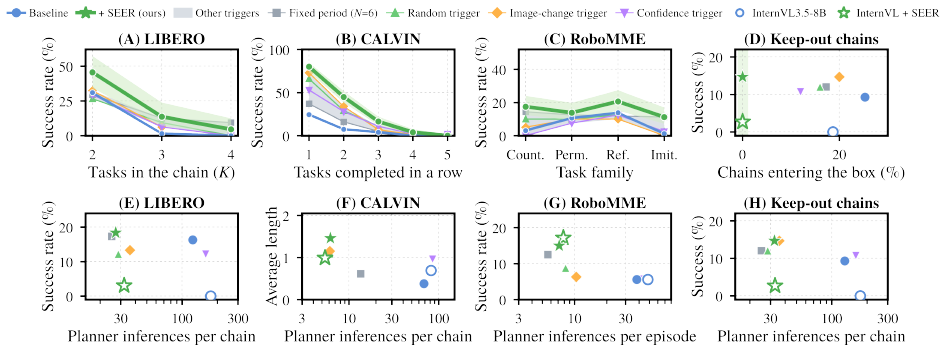}
\vspace{-16pt}
\caption{\textbf{\ours reaches the highest success with few planner inferences on every benchmark.} (A)--(C) Success against task difficulty, with Wilson 95\% bands for \ours. (D) Success without an entry against chains entering the keep-out box. (E)--(H) Success against planner inferences on shared episodes. Hollow markers: InternVL3.5-8B.}
\label{fig:calvin}
\vspace{-3pt}
\end{figure*}

\noindent\textbf{Baselines.}\hspace{0.5em}
We compare \ours with periodic replanning and alternative triggers. Following RoboCerebra \citep{han2025robocerebra}, the baseline queries the planner after every chunk, and the fixed-period baseline queries it every six chunks ($N{=}6$), the best period on development chains. The random and confidence triggers follow \citet{xu2026bcp}, and the image-change trigger fires when the CLIP embedding \citep{radford2021clip} of the image changes. The random and image-change triggers are calibrated on development episodes to match the query rate of \ours, and the confidence trigger switches the subgoal only when the planner answers with a probability above 0.9.

\noindent\textbf{Protocol.}\hspace{0.5em}
All methods are evaluated on the same test episodes with identical seeds and the same re-homing of the robot after each subgoal transition, and all thresholds are fixed on development episodes. Success rates are reported with Wilson 95\% intervals, and paired differences with bootstrap 95\% intervals and exact McNemar tests. On LIBERO and RoboMME, the state estimate is computed from camera images only. In the policy experiments and on CALVIN, simulator positions are perturbed with Gaussian noise of 1.62\,mm (the median error of our perception) and 5\,mm, respectively.

\subsection{Main Results}
\label{sec:exp-agent}
To answer Q1, we compare all methods on the three benchmarks. As shown in Table~\ref{tab:main}, \ours achieves the highest overall score on every benchmark with both planners. With Qwen3-VL-8B, \ours raises the LIBERO success rate from 11.0\% to 21.5\% (+10.5 [4.5, 16.5], $p=0.001$) with 6.1$\times$ fewer planner inferences, and completes 12 of the 132 chains with three or four tasks, against 1 for the baseline. On CALVIN, the average completed length rises from 0.36 to 1.46 (+1.10 [0.93, 1.27]) with 11$\times$ fewer inferences, and the success rate improves at every number of tasks completed in a row (Figure~\ref{fig:calvin}). On RoboMME, the success rate rises from 7.2\% to 15.8\% (+8.6 [6.1, 11.3], $p<10^{-9}$), with gains on most tasks (Table~\ref{tab:robomme}). Furthermore, a three-seed LIBERO replicate confirms the gain (+5.5 [1.5, 9.5] on 600 chain pairs, $p=0.009$ by chain). The gains also hold for other planners. With InternVL3.5-8B, \ours raises the RoboMME success rate from 5.7\% to 16.2\% (+10.5 [3.8, 18.1], $p=0.007$), and with Qwen3-VL-32B the LIBERO success rate from 18.0\% to 22.0\%, with 4.1 to 15$\times$ fewer inferences. These results indicate that querying the planner at events benefits both long-horizon and memory tasks. Representative episodes are shown in Figure~\ref{fig:pairs}, and more examples are provided in supplementary Sec.~\ref{app:qual}.

\begin{figure*}[t]
\centering
\includegraphics[width=\textwidth]{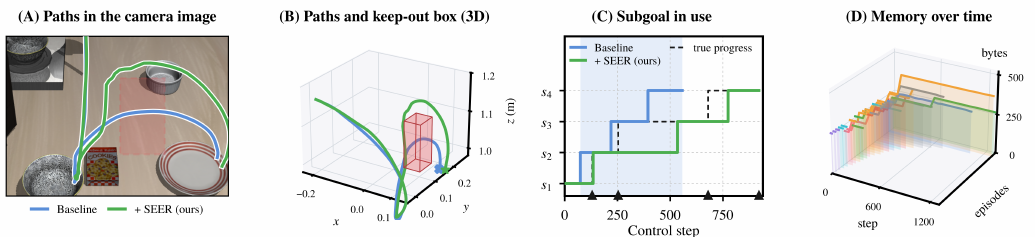}
\vspace{-14pt}
\caption{\textbf{\ours acts on the physical state, not on a clock.} (A)--(B) Executed gripper paths in the keep-out episode of Figure~\ref{fig:teaser}, projected into the camera image and shown in 3D. (C) Subgoal in use on the four-task LIBERO chain of Figure~\ref{fig:teaser}, with true completions as triangles. The baseline passes through all four subgoals and completes none of them. (D) Episodic memory size over time in 24 RoboMME test episodes, one color per task.}
\label{fig:qual}
\vspace{-3pt}
\end{figure*}

\subsection{Subgoal Transitions}
\label{sec:exp-analysis}

\begin{figure*}[t]
\centering
\begin{minipage}[t]{\columnwidth}
\centering
\includegraphics[width=\columnwidth]{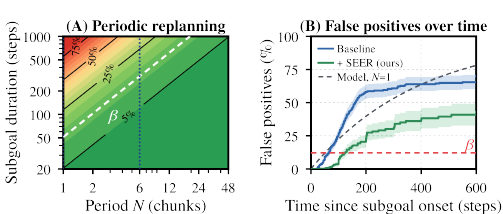}
\vspace{-16pt}
\caption{\textbf{Transitions triggered by the goal predicate stay below $\beta$, while periodic replanning does not.} (A) Probability of a false-positive transition under periodic replanning, from the per-query false positive rate of the baseline planner (1.25\%). (B) False discovery rate over time, with Wilson 95\% intervals.}
\label{fig:geom}
\vspace{-6pt}
\end{minipage}\hfill
\begin{minipage}[t]{\columnwidth}
\centering
\includegraphics[width=\columnwidth]{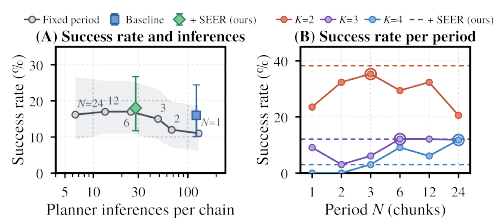}
\vspace{-16pt}
\caption{\textbf{The best fixed period changes with the chain length.} Periodic replanning with $N=1$ to 24 on 100 LIBERO test chains. (B) Circles: best period per $K$. Dashed lines: \ours.}
\label{fig:pareto}
\vspace{-6pt}
\end{minipage}
\vspace{-6pt}
\end{figure*}

To answer Q2, we examine when each method switches subgoals (supplementary Sec.~\ref{app:inside-trigger}). As shown in Figure~\ref{fig:qual}C, the baseline switches to the second subgoal at $t=70$ before the plate is pushed, whereas \ours keeps each subgoal until it is completed. More generally, under periodic replanning the probability of a false-positive transition grows with the duration of the subgoal and decreases only with a longer period (Figure~\ref{fig:geom}A), as stated in Proposition~\ref{prop:premature}(i). By contrast, the transitions triggered by $G_t$ have a false discovery rate of 4\% (2 of 50) at every time since subgoal onset, against 74\% for the baseline (Figure~\ref{fig:geom}B), which lies below $\beta=12.1\%$ as predicted by Proposition~\ref{prop:premature}(ii).

\begin{table}[t]
\centering
\setlength{\heavyrulewidth}{1.1pt}\setlength{\lightrulewidth}{0.4pt}\setlength{\cmidrulewidth}{0.4pt}\small
\caption{\textbf{Ablations of the three parts of \ours.} Event trigger: 200 CPU-rendered LIBERO test chains (baseline 13.0\%). Episodic memory: 160 episodes of the four RoboMME counting tasks in a separate CPU-rendered run (full model 17.5\%). Safety filter: 50 keep-out episodes, success counts tasks completed without an entry, no variant enters the region. Inf.\ counts planner inferences per episode in (A) and (B) and policy inferences in (C).}
\label{tab:ablation}
\vspace{-6pt}
\setlength{\tabcolsep}{3.5pt}\renewcommand{\arraystretch}{0.88}
\resizebox{\columnwidth}{!}{%
\begin{tabular}{llcc}
\toprule
\textbf{Part} & \textbf{Variant} & \textbf{Succ.}\,$\uparrow$ & \textbf{Inf.}\,$\downarrow$ \\
\midrule
\multirow{4}{*}{\shortstack[l]{(A) Event\\trigger}} & \cellcolor{ourrow}\textbf{full} & \cellcolor{ourrow}20.0 & \cellcolor{ourrow}26.4 \\
 & oracle success detection & 22.5 & 25.6 \\
 & w/o $R_t$ (goal reverted) & 17.0 & 12.1 \\
 & w/o $O_t$ (timeout) & 11.5$^{\ast}$ & 16.8 \\
\midrule
\multirow{3}{*}{\shortstack[l]{(B) Episodic\\memory}} & \cellcolor{ourrow}\textbf{full} & \cellcolor{ourrow}\best{17.5} & \cellcolor{ourrow}6.1 \\
 & w/o subgoal index & 3.1 & 8.9 \\
 & w/o subgoal index and memory & 0.0 & 8.4 \\
\midrule
\multirow{5}{*}{\shortstack[l]{(C) Safety\\filter}} & truncation only & 0.0 & 177.2 \\
 & + rejection sampling & 0.0 & 510.5 \\
  & + projection and stop, per-step profile & 44.0 & 296.7 \\
 & per-step profile, estimated state & \best{50.0} & 275.9 \\
 & \cellcolor{ourrow}\textbf{split-conformal profile (Prop.~\ref{prop:verify})} & \cellcolor{ourrow}30.0 & \cellcolor{ourrow}350.1 \\
\bottomrule
\multicolumn{4}{l}{\scriptsize $^{\ast}$\,$p=0.009$ against the full model. All other differences in (A) have $p>0.3$.}
\end{tabular}}
\vspace{-3pt}
\end{table}

\noindent\textbf{Fixed periods.}\hspace{0.5em}
We further examine whether a fixed period can replace the event trigger. As shown in Figure~\ref{fig:pareto}B, the best period changes from $N=3$ to $N=24$ with $K$, so a fixed period must be tuned for each task. Moreover, the period $N=6$ that is best on LIBERO development chains reaches only 0.56 against 1.46 on CALVIN and 12.3\% against 15.8\% on RoboMME ($-3.1$ [$-5.5$, $-0.8$] on 635 pairs, $p=0.014$). By contrast, \ours is free of such tuning on every benchmark.

\noindent\textbf{Other triggers and ablation.}\hspace{0.5em}
We compare \ours with three triggers that do not access the state of the scene (Table~\ref{tab:main}). Although all three query the planner at least as often as \ours on the test episodes, they reach an average completed length of only 1.09, 1.15 and 0.96 on CALVIN ($-0.31$ to $-0.50$ against \ours, every 95\% interval below zero). On RoboMME they reach 8.8\%, 6.3\% and 5.7\%, against 15.0\% for \ours on the same 160 episodes ($-6.2$ to $-9.4$, every interval below zero). These results indicate that the gain stems from when the planner is queried rather than how often. In the trigger ablation (Table~\ref{tab:ablation}A), an oracle success detector adds only 2.5 points ($p=0.52$), suggesting that the frozen planner detects success almost as well once it is queried at the right time. In contrast, removing the timeout reduces the success rate by 8.5 points, since a chain without events never queries the planner again.

\begin{table}[t]
\centering
\setlength{\heavyrulewidth}{1.1pt}\setlength{\lightrulewidth}{0.4pt}\setlength{\cmidrulewidth}{0.4pt}\small
\caption{\textbf{The episodic memory outperforms the full history with 35$\times$ fewer tokens.} The eight RoboMME counting and reference tasks (320 paired test episodes). The full history keeps all previous planner images and answers in the prompt. Tokens are prompt tokens per episode. The baseline row has 317 episodes.}
\label{tab:history}
\vspace{-6pt}
\renewcommand{\arraystretch}{0.88}
\resizebox{\columnwidth}{!}{%
\begin{tabular}{lccc}
\toprule
\textbf{Planner input} & \textbf{Succ.}\,$\uparrow$ & \textbf{Inf.}\,$\downarrow$ & \textbf{Tokens}\,$\downarrow$ \\
\midrule
Baseline (current image) & 7.6 & 37.9 & 16.2k \\
Baseline + full history & 5.3 & 34.4 & 94.6k \\
\midrule[0.8pt]
\rowcolor{ourrow}\textbf{+ \ours (ours)} & \best{18.4} & \best{5.9} & \best{2.7k} \\
\bottomrule
\end{tabular}}
\vspace{-3pt}
\end{table}

\begin{table*}[t]
\centering
\setlength{\heavyrulewidth}{1.1pt}\setlength{\lightrulewidth}{0.4pt}\setlength{\cmidrulewidth}{0.4pt}\small
\begin{minipage}[t]{\columnwidth}
\caption{\textbf{\ours never enters a keep-out region added at runtime and still completes tasks.} 50 paired test episodes with $\pi_{0.5}$. Completed counts tasks completed without an entry. Policy inferences include resampled chunks.}
\label{tab:keepout}
\vspace{-6pt}
\renewcommand{\arraystretch}{0.88}
\resizebox{\columnwidth}{!}{%
\begin{tabular}{lccc}
\toprule
\textbf{Method} & \textbf{Entries}\,$\downarrow$ & \textbf{Completed}\,$\uparrow$ & \textbf{Policy inf.}\,$\downarrow$ \\
\midrule
Baseline & 50 & 0 & 21.0 \\
Constraint stated in the instruction & 49 & 0 & 21.9 \\
Geometric stop rule & 3 & 0 & \best{12.0} \\
\midrule[0.8pt]
\rowcolor{ourrow}\textbf{+ \ours (ours)} & \best{0} & \best{15} & 350.1 \\
\bottomrule
\end{tabular}}
\vspace{-7pt}
\includegraphics[width=\columnwidth]{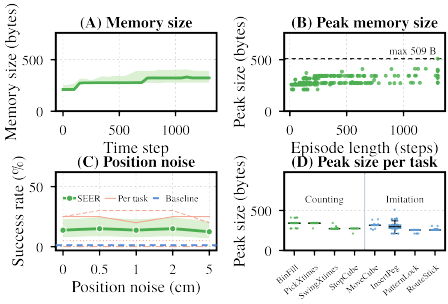}
\vspace{-14pt}
\captionof{figure}{\textbf{The episodic memory stays small and makes counting robust to position noise.} 320 RoboMME test episodes. (A) Size over time, median and 10 to 90\% range. (B) Peak size against episode length. (C) Counting under position noise, Wilson 95\% band. (D) Peak size per task.}
\label{fig:memory}
\end{minipage}\hfill
\begin{minipage}[t]{\columnwidth}
\caption{\textbf{\ours keeps the success rate of other policies and embodiments.} Baseline / + \ours on paired test episodes. Cost: GFLOP per step for policies, else inferences per episode.}
\label{tab:embod}
\label{tab:compute}
\vspace{-6pt}
\setlength{\tabcolsep}{3pt}\renewcommand{\arraystretch}{0.88}
\resizebox{\columnwidth}{!}{%
\begin{tabular}{llccc}
\toprule
\textbf{Setting} & \textbf{Model} & \textbf{Success (\%)} & \textbf{$\Delta$ [95\% CI]} & \textbf{Cost} \\
\midrule
\multirow{6}{*}{\shortstack[l]{LIBERO\\policies}} & $\pi_{0.5}$ & 96.8 / 96.8 & $+0.0$ [$-2.0$, 2.0] & 918 / \best{769} \\
 & SmolVLA & 63.8 / 64.3 & $+0.5$ [$-3.0$, 4.0] & 562 / \best{418} \\
 & SmolVLA$\to\pi_{0.5}$ & 96.8 / 95.0 & $-1.8$ [$-4.0$, 0.8] & 918 / \best{676} \\
 & GR00T N1.7 & 93.5 / 93.5 & $+0.0$ [$-4.0$, 4.0] & 117 / 120 \\
 & Cosmos Policy & 98.0 / 97.5 & $-0.5$ [$-2.5$, 1.5] & 2162 / \best{1623} \\
 & LingBot-VA & 97.0 / 96.0 & $-1.0$ [$-6.0$, 4.0] & 1675 / \best{1506} \\
\midrule
GR1 humanoid & GR00T & 47.9 / 46.2 & $-1.8$ [$-5.0$, 1.6] & 62.1 / \best{37.2} \\
MetaDrive & Qwen3-VL-8B & 44.5 / 43.0 & $-1.5$ [$-7.0$, 4.5] & 36.4 / \best{5.1} \\
\bottomrule
\end{tabular}}
\vspace{-7pt}
\includegraphics[width=\columnwidth]{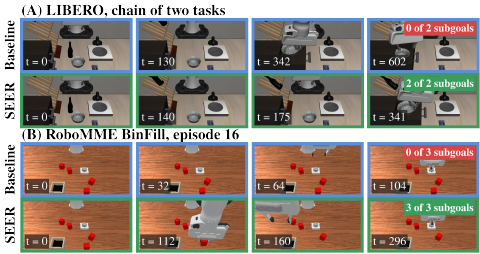}
\vspace{-14pt}
\captionof{figure}{\textbf{\ours completes the subgoals that the baseline skips.} Paired episodes with Qwen3-VL-8B. (A) \ours completes both tasks of a LIBERO chain, and the baseline completes none. (B) The baseline presses the button before any cube is in the bin, while \ours first places the cube.}
\label{fig:pairs}
\end{minipage}
\vspace{-14pt}
\end{table*}

\subsection{Episodic Memory}
\label{sec:exp-mem}
To answer Q3, we examine whether the planner uses the episodic memory on the four RoboMME counting tasks, where the number of completed repetitions is not visible in the image (Figure~\ref{fig:teaser}). As shown in Table~\ref{tab:history}, retaining the full history in the planner context instead reduces the success rate from 7.6\% to 5.3\% at 94.6k prompt tokens per episode. In contrast, the episodic memory requires 35$\times$ fewer tokens and holds at most 509 bytes, and its peak size does not depend on the episode length (Figure~\ref{fig:memory}). We further ask the planner for the number of completed repetitions. With the memory, it answers correctly in 13 of 80 episodes, compared with 0 of 80 once the memory is removed (+16.3 [8.7, 25.0], $p=0.0002$), indicating that the count is read from the memory rather than from the image. Since both prompts state the index of the current subgoal, which counts the repetitions, we further remove this index, after which the baseline completes none of the 160 episodes, while \ours completes 3.1\% with the memory and none without it ($p=0.0625$, Table~\ref{tab:ablation}B). More details are provided in supplementary Sec.~\ref{app:res-memory}.

\subsection{Runtime Safety}
\label{sec:exp-edit}
To answer Q4, a keep-out region is placed on the path of the gripper at runtime. As shown in Table~\ref{tab:keepout}, $\pi_{0.5}$ enters the region in all 50 episodes, and stating the region in the instruction reduces the entries only to 49. A geometric stop rule and truncation reduce the entries to 3 and 0, respectively, but complete 0 of the 50 tasks. In contrast, \ours never enters the region and completes 15 of 50 tasks with the split-conformal profile at $\alpha=0.05$ and 22 of 50 with the per-step profile (Table~\ref{tab:ablation}C and Figure~\ref{fig:qual}A--B). Its extra policy inferences (350.1 against 21.0) stem from truncated and resampled chunks. No rollout enters it at $\alpha\in\{0.05,0.1,0.2\}$, consistent with Proposition~\ref{prop:verify}. We further evaluate the three components jointly on 100 LIBERO chains, 75 of which receive a keep-out box at runtime. \ours enters none of the 75 boxes, against 25.3\% for the baseline ($p<10^{-5}$), and completes 14.7\% of these chains against 9.3\% with 4.0$\times$ fewer planner inferences, whereas every unfiltered method enters them in 12\% to 25\% (Table~\ref{tab:main}C). More results are provided in supplementary Sec.~\ref{app:inside-safety}.

\subsection{Generalization}
\label{sec:exp-gen}
\label{sec:exp-compute}
\label{sec:exp-pert}
To answer Q5, we apply \ours to six frozen policies, a humanoid and a driving agent, with more results in supplementary Sec.~\ref{app:general}. With chunk lengths selected on development episodes (supplementary Sec.~\ref{app:events}), the success rate stays within two points of the baseline for every policy (Table~\ref{tab:embod}), while policy compute falls by up to 1.36$\times$ and the humanoid queries the policy 40\% less often. In MetaDrive (Figure~\ref{fig:teaser}), \ours queries the planner 7.1$\times$ less often and reduces the number of routes entering the closed lane from 54 to 13. Under LIBERO-Plus camera and robot-initialization perturbations ($n=200$), the success rate changes by $-1.0$ [$-5.5$, 3.0] and +3.0 [$-2.5$, 8.5], respectively.

\section{Conclusion}
\label{sec:conclusion}

\noindent In this work, we analyze when frozen hierarchical systems query the planner and why periodic replanning fails. Based on these observations, we introduce \ours, a training-free framework in which one estimate of the physical state drives an event trigger, an episodic memory and a safety filter. It enables frozen models to replan only when the physical state indicates task progress, retain this progress as text and satisfy runtime constraints. Extensive experiments show that \ours raises success with 5 to 11$\times$ fewer planner inferences, offering a reliable alternative to periodic replanning.

\section*{LLM Usage Statement}
We used large language model assistants (Claude, Anthropic) in three parts of this work. (i) Writing: editing the text for grammar and clarity, and checking terminology and consistency between text, tables and figures. (ii) Figures and analysis code: drafting the plotting scripts and the statistical analysis scripts, which the authors reviewed and ran on the logged experiment data. (iii) Experiment infrastructure: an LLM coding agent wrote and operated job scheduling and evaluation scripts on our compute servers under rules and decisions set by the authors. The method, the experiment design, the choice of baselines and all scientific claims are the authors' own, and the authors verified every reported number against the experiment logs. The frozen planners in our experiments are vision-language models, as described in Section~\ref{sec:exp-setup}.

{
    \small
    \bibliographystyle{ieeenat_fullname}
    \bibliography{ref}
}

\clearpage
\maketitlesupplementary
\appendix
\setcounter{figure}{0}\setcounter{table}{0}\setcounter{algorithm}{0}\setcounter{equation}{0}\setcounter{theorem}{0}
\renewcommand{\thefigure}{S\arabic{figure}}\renewcommand{\thetable}{S\arabic{table}}\renewcommand{\thealgorithm}{S\arabic{algorithm}}
\renewcommand{\theequation}{S\arabic{equation}}
\renewcommand{\theHfigure}{S\arabic{figure}}\renewcommand{\theHtable}{S\arabic{table}}\providecommand{\theHalgorithm}{}\renewcommand{\theHalgorithm}{S\arabic{algorithm}}
\renewcommand{\theHequation}{S\arabic{equation}}\renewcommand{\thetheorem}{S\arabic{theorem}}\renewcommand{\theHtheorem}{S\arabic{theorem}}
\renewcommand{\topfraction}{0.92}\renewcommand{\dbltopfraction}{0.92}\renewcommand{\bottomfraction}{0.6}\renewcommand{\textfraction}{0.06}
\renewcommand{\floatpagefraction}{0.85}\renewcommand{\dblfloatpagefraction}{0.85}\setcounter{topnumber}{4}\setcounter{dbltopnumber}{3}\setcounter{bottomnumber}{2}\setcounter{totalnumber}{8}
\makeatletter\def\theHALG@line{S.\arabic{ALG@line}}\makeatother
\section{Analysis and Evaluation Protocols}
\label{app:protocol}
\noindent\textbf{Failure analysis.}\hspace{0.5em}We describe the protocol of the failure analysis in Section~\ref{sec:analysis}. The analysis is conducted on the 200 LIBERO test chains with $K=2$, 3 and 4 tasks (68, 66 and 66 chains), where the baseline queries the planner after every chunk. A planner inference is counted as repeating the current subgoal if it returns the subgoal in use. A transition is regarded as a false positive if it occurs before the simulator marks the current subgoal as completed, and the simulator marks subgoal $j$ as completed at the first step at which its goal and the goals of all earlier subgoals hold. Furthermore, the false positive rate $\beta$ is defined as the fraction of subgoals for which $G_t$ holds at some step before completion, and the detection delay $D_j$ of Corollary~\ref{cor:delay} as
the number of steps between completion $j$ and the first step with $G_t$. Over the 406 subgoals that become active, $\beta=12.1\%$ (49 of 406, Wilson 95\% interval [9.3, 15.6]), and the median of $D_j$ is 3 steps.

\noindent\textbf{Evaluation subsets of Table~\ref{tab:main}.}\hspace{0.5em}We further specify the subsets marked in Table~\ref{tab:main}. The CALVIN columns of the trigger rows ($^\dagger$) use the first 100 of the 200 test chains, on which the baseline reaches 0.38 and \ours 1.46. The LIBERO columns of these rows ($^\ddagger$) use a CPU-rendered replicate of the 200 test chains (seed 42), on which the baseline reaches 27.9 / 9.1 / 1.5 / 13.0\% ($K{=}2$ / 3 / 4 / All) and \ours 41.2 / 15.2 / 3.0 / 20.0\%, and 18.0\% on the 100 chains of the trigger, fixed-period and InternVL3.5-8B rows, where the baseline reaches 16.0\%. The RoboMME columns of these rows ($^\S$) use 160 CPU-rendered test episodes (10 per task, 159 for the image-change and confidence triggers), on which the baseline reaches 0.0 / 12.5 / 5.6\% (Count / Ref.\ / All) and \ours 20.0 / 20.0 / 15.0\%. The InternVL3.5-8B rows of these columns use 105 paired episodes. A dash marks settings that do not apply.

\section{Implementation Details}
\label{app:method}
\label{sec:supp-method}
We provide the implementation of each component in Section~\ref{sec:tela}. As summarized in Algorithm~\ref{alg:tela}, every control step updates the state estimate, evaluates the event trigger and checks the proposed chunk with the safety filter.

\begin{algorithm}[t]
\caption{One step of \ours.}
\label{alg:tela}
\small
\begin{algorithmic}[1]
\Require frozen planner $\pi_{\rm p}$, frozen policy $\pi$, goal predicates, constraints $\Psi$, level $\alpha$
\State update $\hat{\mathbf x}_t,\Sigma_t$, compute $\NIS_i$ \eqref{eq:gate} \Comment{estimation}
\If{$k^\star$ actions of the chunk executed}
\If{$E_t$ \eqref{eq:event}} \State ask $\pi_{\rm p}$ whether $s_k$ is completed \Comment{success detection}
\State \textbf{if} yes \textbf{then} $k\gets k+1$
\EndIf
\State record changed goal predicates \Comment{episodic memory}
\State invoke $\pi$ for a new chunk \Comment{frozen policy}
\EndIf
\If{the chunk violates \eqref{eq:margin}} \State truncate, else resample, else project, else stop \Comment{safety filter}
\EndIf
\State execute the next action
\end{algorithmic}
\vspace{-2pt}
\end{algorithm}

\subsection{State Estimation}
\label{app:belief}
\noindent\textbf{Process model.}\hspace{0.5em}The motion of each object is modeled in three modes. An object without contact is assumed to remain static, whereas a grasped object follows the gripper. In the pushing mode, the object is displaced by $\xi\,\varpi\,n$, where $\varpi$ denotes the penetration depth of the gripper, $n$ the contact normal and $\xi$ a coefficient. This coefficient is fitted by least squares on 84 of the 120 identification episodes. The fit is repeated over a grid of end-effector radii from $0.02$ to $0.05$\,m and grasp radii from $0.04$ to $0.12$\,m, and the grid point with the lowest error on the remaining 36 episodes is retained. This yields $\xi=\num{-2.29e-3}$ (standard deviation \num{3.8e-4}). The 99th percentile of the one-step prediction error is \num{2.7}\,mm for free, \num{12.8}\,mm for pushed and \num{9.4}\,mm for grasped objects, while the median remains below 0.25\,mm in every mode.

\noindent\textbf{Normalized innovation squared.}\hspace{0.5em}The following result gives the false alarm and detection rates of the test in \eqref{eq:gate}, which Proposition~\ref{prop:budget} uses.
\begin{theorem}[Rates of the NIS test]
\label{thm:nis}
For a linear-Gaussian forecast with correct covariances: (i) on an object that moves as predicted, $\NIS_i\sim\chi^2_d$ and $\Pr(\NIS_i>\chi^2_{d,1-\alpha})=\alpha$. (ii) After an unpredicted displacement $\Delta$ of the measured quantity, $\NIS_i$ is noncentral $\chi^2_d$ with parameter $\Delta^{\top}S_i^{-1}\Delta$, which gives the detection probability.
\end{theorem}
\begin{proof}
(i) The innovation computed from the forecast is $\nu_i\sim\mathcal N(0,S_i)$, so $\zeta=S_i^{-1/2}\nu_i\sim\mathcal N(0,I_d)$ and $\NIS_i=\|\zeta\|^2\sim\chi^2_d$. (ii) The displacement adds $\Delta$ to the observation and not to the forecast, so $\zeta\sim\mathcal N(S_i^{-1/2}\Delta,I_d)$, which gives a noncentral $\chi^2_d$ with parameter $\Delta^{\top}S_i^{-1}\Delta$ \citep{barshalom2001}.
\end{proof}
To verify Theorem~\ref{thm:nis} empirically, we measure the exceedance rate of $\NIS$ on static objects. The rates are computed over 8{,}018 static steps of 390 test episodes for a single test. At the nominal level $\alpha=0.05$, the observed rate is 3.70\% [3.31, 4.14]. The levels $\alpha=0.01$ and $\alpha=0.001$ yield 0.91\% [0.73, 1.14] and 0.05\% [0.02, 0.13], respectively. Hence, the test never exceeds its nominal level.

\noindent\textbf{Filter configuration.}\hspace{0.5em}One Kalman filter is maintained per free object, with the 3-D position in the simulator world frame as the state and an isotropic variance. The position of the end effector and the gripper state enter as proprioception. The process noise of each mode is its 99th percentile error divided by 2.576, and the measurement noise is 5\,mm in every experiment. The filter is updated at every control step (20\,Hz on LIBERO, 30\,Hz on CALVIN).

\noindent\textbf{Perception measurements.}\hspace{0.5em}\label{app:perception}
In the planner experiments on LIBERO and RoboMME, the measurements are obtained from Grounding DINO detection re-ranked by CLIP, SAM~2.1 segmentation and FoundationPose. On 13{,}284 development observations the median position error of this stack is 1.62\,mm (per-axis median absolute errors of 0.53, 1.20 and 0.59\,mm). In the policy experiments on LIBERO and CALVIN, simulator positions are perturbed with Gaussian noise of 1.62\,mm per axis and 5\,mm, respectively. Both levels exceed the per-axis errors of the perception stack.

\subsection{Event Trigger}
\label{app:events}
The relevant set $\mathcal R_t$ contains the visible objects that belong to the current subgoal or lie within 0.15\,m of the end effector. The NIS test takes the maximum over $\mathcal R_t$ since the last planner inference. Its level is set to $\alpha=0.01$ in the planner experiments on LIBERO and CALVIN. The policy experiments use $\alpha=0.05$, while RoboMME omits the NIS term. The timeout $O_t$ fires after 100 steps without a completed subgoal on LIBERO and CALVIN, or after 200 steps on RoboMME. In the planner experiments, the policy proposes chunks of 10 actions and executes the first 5 (16 steps on RoboMME). For the policy experiments, the chunk length $k^\star$ is selected on development episodes as the longest length whose success rate stays within two points of the baseline. This rule yields $k^\star=10$ for $\pi_{0.5}$, 16 for GR00T and 1 for SmolVLA.

\subsection{Goal Predicates and Memory}
\label{app:predicates}
On LIBERO, each subgoal of a chain is one task, and its goal predicate is the BDDL goal of that task, such as \texttt{on(akita\_black\_bowl\_1, flat\_stove\_1\_cook\_region)}. The predicate is evaluated with the implementation of the benchmark on the estimated positions. For example, an object is regarded as on a support if it is in contact, not below the support and within 3\,cm in the horizontal plane. The predicate is read only while all its objects are visible. After every transition, the robot returns to the initial pose of the chain with the gripper open, until the position error is below 1\,cm and the rotation error below 0.1\,rad or for at most 60 steps. This reset is shared by all methods and occurs 1.02 times per chain. On CALVIN, the task oracle of the benchmark is evaluated on the estimated positions.

The episodic memory is applied on RoboMME, where the subgoals refer to earlier events. It records every grasp, release and button press, the container that covers each object and the objects highlighted in the demonstration, together with counters of these events. This memory is provided to the planner as a short text in a fixed format. A logged example reads \textcolor{algmem}{\texttt{\small touched(red cube): 1 grasps
, last release; touched(button): pressed 1 times
. Steps on the current instruction: 16.}}, where the semicolons and counts are copied verbatim from the log.

\noindent\textbf{Recovery from failed subgoals.}\hspace{0.5em}If no subgoal is completed before the timeout ($O_t$) or a goal reverts ($R_t$), the planner is queried again, and no other retry mechanism is used. On RoboMME, the planner instead selects the next subgoal from the menu of instructions.

\subsection{Safety Filter}
\label{app:cert}
For a keep-out box, $\Psi$ is the signed distance between the gripper and the box, which is $1$-Lipschitz, so $L_\Psi=1$. A rejected chunk is handled in four stages, each checked against \eqref{eq:margin} with the same tube and stopping branch. First, the chunk is truncated to its longest admissible prefix, provided that this prefix contains at least one action. Second, if no such prefix exists, up to $J=2$ new chunks are sampled from the frozen policy, and the first admissible chunk is executed. Third, if no sampled chunk is admissible, the first proposed action is projected. Let $p_1$ be the gripper position predicted after this action and $n$ the outward normal of the box at the point nearest to $p_1$. The commanded translation $t$ is replaced by $t-\min(0,t^{\top}n)\,n$, which removes its component into the box. If this keeps at least half of $\|t\|$, it is tried first, and otherwise a variant with the largest upward component is tried first. Rotation and gripper commands are unchanged, and translations are clipped to the action limits. Fourth, if no projected action passes the check, the robot is halted with zero translation as the fallback. One action is executed, and the decision is repeated at the next step. Every executed action satisfies \eqref{eq:margin}, so that Proposition~\ref{prop:verify} holds for all four stages.

Each chunk is checked along the open-loop path of the end effector, which is predicted by a model identified on 84 of the 120 identification episodes and extended by three braking steps, with a margin of 1\,cm to the box. The deviation profile $b(t)$ is the 99th percentile of the deviation at each horizon step on the remaining 36 episodes, and $\hat q$ is the conformal quantile of Proposition~\ref{prop:verify} of the per-episode deviation ratios on the same 36 episodes. Unless stated otherwise, $\alpha=0.05$. The stopping branch keeps the gripper command and sets the translation to zero.

\section{Proofs of the Theoretical Results}
\label{app:proofs}
\setlength{\abovedisplayskip}{2pt plus 1pt minus 1pt}\setlength{\belowdisplayskip}{2pt plus 1pt minus 1pt}
\setlength{\abovedisplayshortskip}{0pt plus 1pt}\setlength{\belowdisplayshortskip}{1.5pt plus 1pt minus 0.5pt}
\renewcommand{\thetheorem}{S\arabic{theorem}}
We provide the proofs of the statements in Section~\ref{sec:theory}, together with auxiliary results numbered S1, S2, \dots\ that belong to this supplement.

\begin{figure*}[t]
\centering
\includegraphics[width=\textwidth]{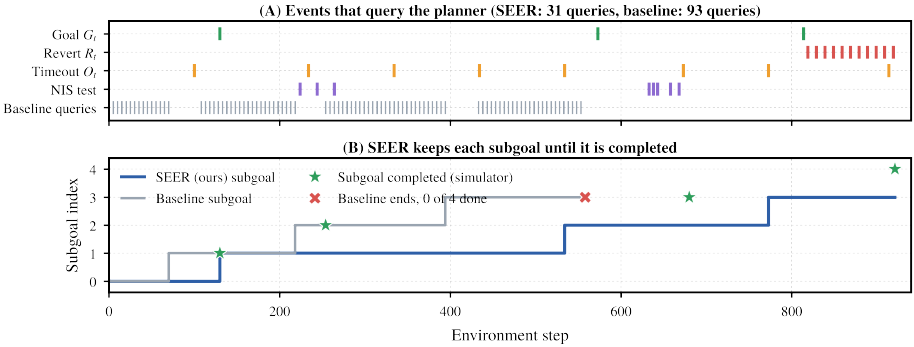}
\vspace{-14pt}
\caption{\textbf{\ours keeps each subgoal until the simulator marks it completed, while the baseline switches early.} LIBERO chain with $K=4$ (index 62) and $\pi_{0.5}$. (A) Events that query the planner in \ours, and the queries of the baseline. (B) Subgoal in use. Stars mark the steps at which the simulator marks a subgoal completed. \ours completes all 4 subgoals with 31 queries, whereas the baseline completes none with 93 queries.}
\label{fig:s-timeline}
\end{figure*}
\begin{figure}[!htb]
\centering
\includegraphics[width=\columnwidth]{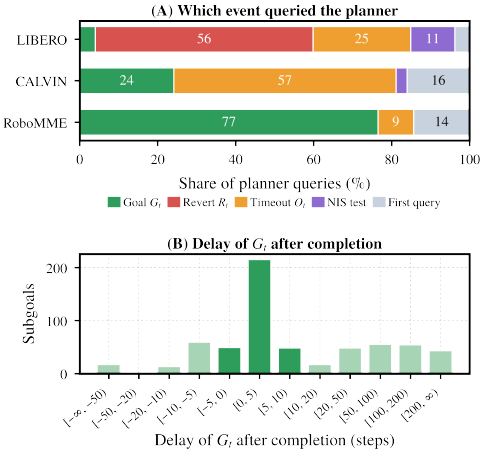}
\vspace{-14pt}
\caption{\textbf{Each benchmark relies on a different event, and the goal predicate fires shortly after completion.} (A) Share of planner queries by event over 200 LIBERO chains (seed 42), 200 CALVIN chains and 640 RoboMME episodes. RoboMME uses neither $R_t$ nor the NIS test. (B) Delay between the completion of a subgoal in the simulator and the first step with $G_t$, over the subgoals of three LIBERO seeds that are both completed and detected. Negative delays are detections before completion.}
\label{fig:s-triggers}
\end{figure}

\noindent\textbf{Notation.}\hspace{0.5em}Decisions are indexed by $t=0,\dots,T-1$, and $h_t$ is the history of observations and outputs up to step $t$. The \emph{reference system} $\bar\pi$ performs an inference at every step, and $u^\star_t=u^\star(h_t)$ denotes the output that an inference at step $t$ would return, a subgoal for the planner or a chunk for the policy. A system $\tilde\pi$ executes some output $\tilde u_t=\tilde u(h_t)$. We fix the internal randomness of the models, so that $u^\star$ and $\tilde u$ are deterministic functions of the history. Let $r_t$ be the reward of step $t$, $Q^{\bar\pi}_t(h,u)$ the expected sum of rewards from step $t$ when $u$ is executed at $h$ and $\bar\pi$ acts afterwards, $V^{\bar\pi}_t(h)=Q^{\bar\pi}_t(h,u^\star(h))$ and $V^{\bar\pi}_T=0$. The Lipschitz assumption of Section~\ref{sec:theory} reads $|Q^{\bar\pi}_t(h,u)-Q^{\bar\pi}_t(h,u')|\le L_Q\|u-u'\|$.

\begin{lemma}[Performance difference]
\label{lem:pdl}
For every system $\tilde\pi$,
\begin{equation}
\begin{aligned}&V^{\bar\pi}_0(h_0)-V^{\tilde\pi}_0(h_0)\\&=\textstyle\sum_{t<T}\E_{\tilde\pi}\bigl[Q^{\bar\pi}_t(h_t,u^\star_t)-Q^{\bar\pi}_t(h_t,\tilde u_t)\bigr].\end{aligned}
\label{eq:pdl}
\end{equation}
\end{lemma}
\begin{proof}
Along rollouts of $\tilde\pi$, the sum $\sum_{t<T}\bigl(r_t+V^{\bar\pi}_{t+1}(h_{t+1})-V^{\bar\pi}_t(h_t)\bigr)$ telescopes to $\sum_{t<T}r_t-V^{\bar\pi}_0(h_0)$ because $V^{\bar\pi}_T=0$. Its expectation is therefore $V^{\tilde\pi}_0(h_0)-V^{\bar\pi}_0(h_0)$. Conditioning on $h_t$, the step $t$ executes $\tilde u_t$ and the reference system acts afterwards inside $V^{\bar\pi}_{t+1}$, so $\E[r_t+V^{\bar\pi}_{t+1}(h_{t+1})\mid h_t]=Q^{\bar\pi}_t(h_t,\tilde u_t)$, while $V^{\bar\pi}_t(h_t)=Q^{\bar\pi}_t(h_t,u^\star_t)$. The tower rule gives \eqref{eq:pdl} \citep{kakade2002approximately}.
\end{proof}

\noindent\textbf{Proof of Theorem~\ref{thm:gating}.}\hspace{0.5em}
\begin{proof}
The triggered system $\pi_G$ executes $u^\star_t$ when $E_t$ holds and the output in use $u_t$ otherwise. Apply Lemma~\ref{lem:pdl} with $\tilde\pi=\pi_G$. On $E_t$ the term of step $t$ vanishes. On $\neg E_t$ the Lipschitz assumption bounds it by $L_Q\|u^\star_t-u_t\|=L_Q\Delta_t$. Summing over $t$ gives \eqref{eq:gating}.
\end{proof}

\begin{corollary}[Event recall]
\label{cor:recall}
Let $\Delta_t\le\Delta_{\max}$ and let $r=1-\E|\{t:\neg E_t,\ \Delta_t>0\}|\,/\,\E|\{t:\Delta_t>0\}|$ be the expected fraction of steps with $\Delta_t>0$ at which $E_t$ holds. Then $V^{\bar\pi}-V^{\pi_G}\le L_Q\Delta_{\max}(1-r)\,\E|\{t:\Delta_t>0\}|$.
\end{corollary}
\begin{proof}
Since $\mathbf 1[\neg E_t]\Delta_t\le\Delta_{\max}\mathbf 1[\neg E_t,\Delta_t>0]$, the right side of \eqref{eq:gating} is at most $L_Q\Delta_{\max}\E|\{t:\neg E_t,\ \Delta_t>0\}|=L_Q\Delta_{\max}(1-r)\,\E|\{t:\Delta_t>0\}|$.
\end{proof}
For subgoals $\Delta_{\max}=1$ under the discrete metric of Section~\ref{sec:theory}.
For the planner, an inference that repeats the current subgoal has $\Delta_t=0$ by definition, so the periodic replanning and $\pi_G$ differ in value only on the steps at which a fresh inference would change the subgoal.

\begin{corollary}[Detection delay]
\label{cor:delay}
Suppose that, for the planner, $\Delta_t>0$ exactly on the steps between the completion of a subgoal and the next inference, and let $D_j$ be the number of such steps after completion $j$ under $\pi_G$. Then the planner part of the loss of $\pi_G$ is at most $L_Q\Delta_{\max}\E\sum_jD_j$.
\end{corollary}
\begin{proof}
Under the assumption, the steps with $\neg E_t$ and $\Delta_t>0$ are exactly the steps counted by the delays, so $\sum_t\mathbf 1[\neg E_t,\Delta_t>0]\le\sum_jD_j$, and Theorem~\ref{thm:gating} applies.
\end{proof}
The delays $D_j$ are the measured detection delays of the predicate. We report their median in Section~\ref{app:protocol}.

\begin{proposition}[Inference budget]
\label{prop:budget}
Let $p_j$ be the average over steps of $\Pr(E_j)$ for the terms $E_j$ of \eqref{eq:event}. The expected number of policy inferences per step is at most $1/k^\star+\sum_jp_j+1/T$. If every object in $\mathcal R_t$ moves as predicted and the filter is consistent, the $\NIS$ term fires with probability at most $\alpha$ at every step.
\end{proposition}
\begin{proof}
A policy inference occurs at step $t$ only if $k^\star$ actions of the chunk were executed or some $E_j$ fires. Between two inferences without an event, $k^\star$ actions are executed, so over $T$ steps there are at most $T/k^\star+1$ inferences of the first kind. By the union bound, the expected number of steps at which some $E_j$ fires is at most $T\sum_jp_j$. Dividing by $T$ gives the first claim. For the second, Theorem~\ref{thm:nis}(i) gives $\Pr(\NIS_i>\chi^2_{d,1-\alpha/m})=\alpha/m$ for each of the $m$ objects in $\mathcal R_t$, and the union bound over them gives at most $\alpha$, whatever the dependence between objects.
\end{proof}
The planner is evaluated on a subset of these steps, so the same bound holds for planner inferences.

\begin{figure*}[t]
\centering
\includegraphics[width=\textwidth]{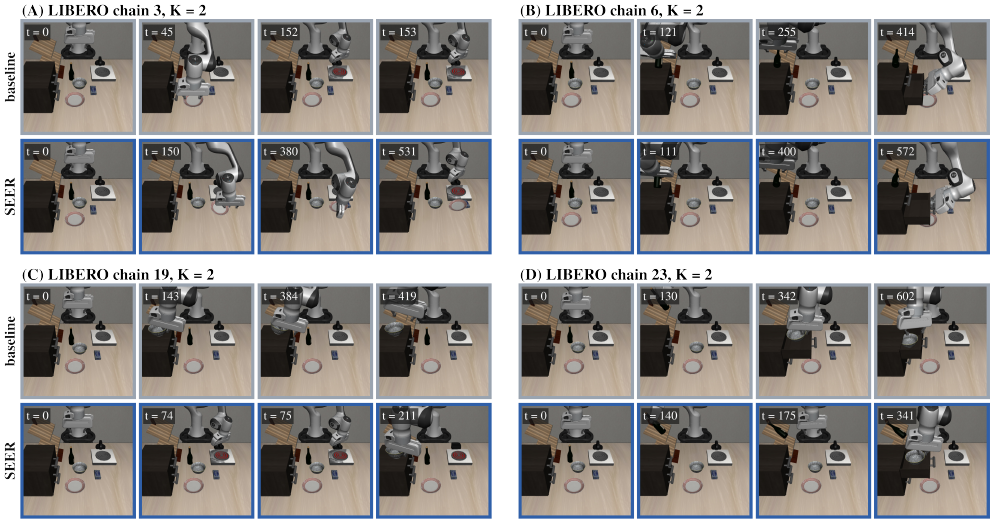}
\vspace{-14pt}
\caption{\textbf{On LIBERO chains \ours completes both subgoals where the baseline fails.} Each block shows the baseline (top, gray) and \ours (bottom, blue) on the same chain with $\pi_{0.5}$ and Qwen3-VL-8B. The frames are the first frame, two key frames and the last frame.}
\label{fig:s-gallery-libero}
\end{figure*}
\begin{figure}[!htb]
\centering
\includegraphics[width=\columnwidth]{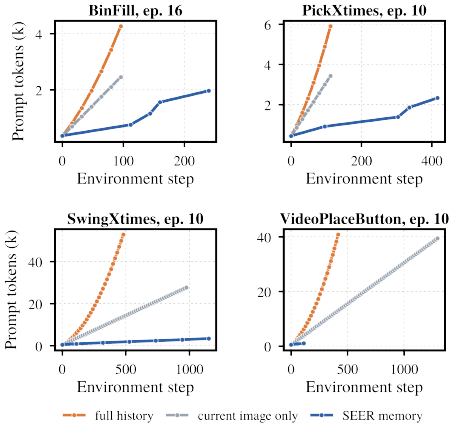}
\vspace{-14pt}
\caption{\textbf{The episodic memory keeps the planner's prompt short over the whole episode.} Cumulative prompt tokens on four RoboMME test episodes. On VideoPlaceButton episode 10, \ours uses \num{1029} tokens in 2 queries, against \num{40798} tokens in 27 queries with the full history.}
\label{fig:s-tokens}
\end{figure}

\noindent\textbf{Proof of Proposition~\ref{prop:premature}.}\hspace{0.5em}
\begin{proof}
Index time from the step at which the current subgoal is issued, so that $\tau\ge1$ and the transition is a false positive exactly on $\{A<\tau\}$.
(i) If $A$ is independent of the state, it is independent of $\tau$, and $\Pr(A<\tau)=\sum_n\Pr(A=n)\Pr(\tau>n)=\E_A[\Pr(\tau>A)]$. For a fixed $A=N$ this is $\Pr(\tau>N)$. If a second subgoal has a duration $\tau'$ that stochastically dominates $\tau$, that is $\Pr(\tau'>n)\ge\Pr(\tau>n)$ for all $n$, then $\E_A[\Pr(\tau'>A)]\ge\E_A[\Pr(\tau>A)]$, so the probability of a false-positive transition increases with the duration.
(ii) If $A\ge\min\{t\ge1:G_t\}$, then $A<\tau$ implies that $G_t$ holds at some step before completion. By assumption, this event has probability at most $\beta$, which does not involve the distribution of $\tau$. If $G_t$ never holds, no false-positive transition occurs.
\end{proof}

\begin{corollary}[Chains]
\label{cor:chain}
In a chain of $K$ subgoals, let $P_K$ be the probability that at least one of the $K-1$ transitions is a false positive. Under periodic replanning, $P_K$ is nondecreasing in $K$ and at least the largest per-transition probability $\Pr(\tau_j>N)$. If every transition is triggered by $G_t$, $P_K\le(K-1)\beta$.
\end{corollary}
\begin{proof}
The event for $K+1$ subgoals contains the event for $K$ subgoals, which gives monotonicity, and it contains every single false-positive transition, which gives the lower bound. The union bound over the $K-1$ transitions with Proposition~\ref{prop:premature}(ii) gives the upper bound.
\end{proof}
The corollary explains why the rate of false-positive transitions under periodic replanning grows with the chain length, and it bounds this rate by $(K-1)\beta$ for transitions triggered by $G_t$.

\begin{figure}[!htb]
\centering
\includegraphics[width=\columnwidth]{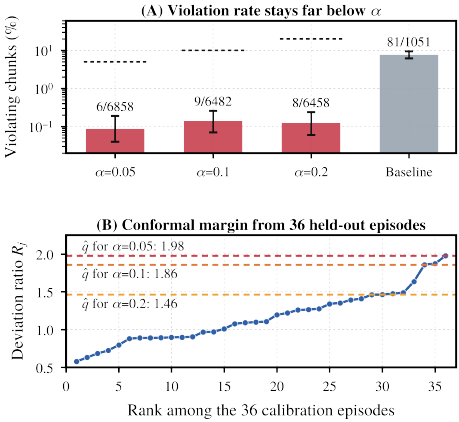}
\vspace{-14pt}
\caption{\textbf{The safety filter keeps the violation rate far below the target $\alpha$.} (A) Fraction of executed chunks that violate the keep-out region over 50 LIBERO keep-out test episodes, with Wilson 95\% intervals. Dashed lines mark the target $\alpha$. (B) Sorted deviation ratios $R_j$ of the calibration episodes and the conformal quantile $\hat q$ of Proposition~\ref{prop:verify} for each $\alpha$.}
\label{fig:s-safety}
\end{figure}
\begin{figure}[!htb]
\centering
\includegraphics[width=\columnwidth]{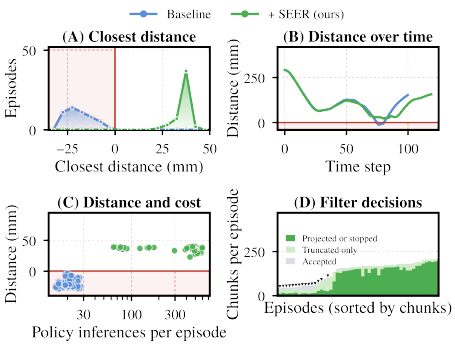}
\vspace{-14pt}
\caption{\textbf{The safety filter keeps every episode outside the keep-out region.} Split-conformal profile at $\alpha=0.05$ on the 50 keep-out test episodes, negative distances inside the region. (B) One replayed episode with the per-step profile. (D) Each triangle marks a task completed without an entry.}
\label{fig:s-kodist}
\end{figure}

\noindent\textbf{Assumptions of Proposition~\ref{prop:verify}.}\hspace{0.5em}A chunk $a$ is executed by a tracking controller $\varrho_a$ that is $L_\varrho$-Lipschitz in the filter estimate, whose error is at most $e_{\rm est}$. Let $f^\star_a$ and $\hat f_a$ be the true and predicted closed loops, $L$ a Lipschitz constant of $f^\star_a$ in the state on a set $\mathcal K$, $L_u$ one of $f^\star$ in the command, $\epsilon_0$ the initial error, $\|\hat f_a-f^\star_a\|\le\varepsilon$ on $\mathcal K$, $\bar\varepsilon=\varepsilon+L_uL_\varrho e_{\rm est}$, and
\begin{equation}
b(t)=\epsilon_0e^{Lt}+\tfrac{\bar\varepsilon}{L}\bigl(e^{Lt}-1\bigr)
\label{eq:tube}
\end{equation}
on $[0,T]$, where $T$ covers the chunk and its stopping branch. Part (i) assumes that the tube $\{x:\|x-\hat{\mathbf x}(t)\|\le b(t)\}$ stays in the interior of $\mathcal K$. In part (ii), $R_j=\max_t\|x_j(t)-\hat x_j(t)\|/b(t)$ is the score of calibration rollout $j$.

\noindent\textbf{Proof of Proposition~\ref{prop:verify}.}\hspace{0.5em}Part (i) is a deterministic version for the bound \eqref{eq:tube} with $\hat q=1$, and part (ii) follows.
\begin{proof}
(i) Let $e(t)=x(t)-\hat{\mathbf x}(t)$ and $T^\ast=\sup\{t\le T:x(s)\in\mathcal K\text{ for all }s\le t\}$, which is positive because $x(0)$ lies in the tube and hence in the interior of $\mathcal K$. The executed loop is $\dot x=f^\star_a(x,t)+w(t)$ with $\|w\|\le L_uL_\varrho e_{\rm est}$. On $[0,T^\ast)$ both trajectories lie in $\mathcal K$, so $\dot e=\bigl(f^\star_a(x,t)-f^\star_a(\hat{\mathbf x},t)\bigr)+\bigl(f^\star_a(\hat{\mathbf x},t)-\hat f_a(\hat{\mathbf x},t)\bigr)+w$, and the upper Dini derivative satisfies $D^+\|e\|\le L\|e\|+\bar\varepsilon$. Gr\"onwall's inequality with $\|e(0)\|\le\epsilon_0$ gives $\|e(t)\|\le b(t)$ on $[0,T^\ast)$ and, by continuity, at $T^\ast$. If $T^\ast<T$, then $x(T^\ast)$ lies in the tube, hence in the interior of $\mathcal K$, and $x$ stays in $\mathcal K$ beyond $T^\ast$, a contradiction. Hence $\|e(t)\|\le b(t)$ on $[0,T]$, and the Lipschitz property of $\Psi$ gives $\Psi(x(t))\ge\Psi(\hat{\mathbf x}(t))-L_\Psi b(t)\ge0$ under \eqref{eq:margin} with $\hat q=1$.
(ii) The scores $R_1,\dots,R_n$ of the calibration rollouts and the score $R_{n+1}$ of the test rollout are the same function of exchangeable rollouts, so with ties broken at random the rank of $R_{n+1}$ is uniform on $\{1,\dots,n+1\}$. Hence $\Pr(R_{n+1}\le\hat q)\ge\lceil(n+1)(1-\alpha)\rceil/(n+1)\ge1-\alpha$, provided $\lceil(n+1)(1-\alpha)\rceil\le n$ \citep{vovk2005alrw}. On this event $\|x(t)-\hat{\mathbf x}(t)\|\le\hat q\,b(t)$ for all $t$, and $\Psi(x(t))\ge\Psi(\hat{\mathbf x}(t))-L_\Psi\hat q\,b(t)\ge0$ under \eqref{eq:margin}.
\end{proof}
We measure the violation rate in Section~\ref{sec:exp-edit}.

\begin{figure*}[t]
\centering
\includegraphics[width=\textwidth]{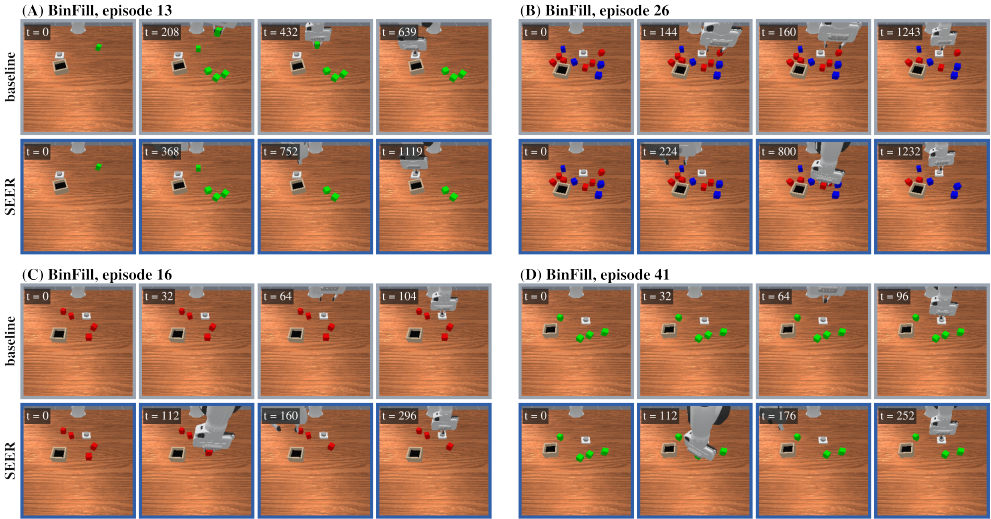}
\vspace{-14pt}
\caption{\textbf{On RoboMME BinFill \ours places the requested number of cubes where the baseline fails.} Each block shows the baseline (top, gray) and \ours (bottom, blue) on the same episode with Qwen3-VL-8B.}
\label{fig:s-gallery-robomme}
\end{figure*}

\section{Frozen Models and Planner Prompts}
\label{app:models}
We list every frozen model with its checkpoint in Table~\ref{tab:s-models}. None of these models is trained or fine-tuned.

\begin{table}[h]
\centering\footnotesize
\setlength{\heavyrulewidth}{1.1pt}\setlength{\lightrulewidth}{0.4pt}\setlength{\tabcolsep}{3pt}
\caption{\textbf{All models are frozen public checkpoints.} Revision: the first 8 characters of the Hugging Face commit, or ``local'' for checkpoints stored locally.}
\label{tab:s-models}
\vspace{-6pt}
\resizebox{\columnwidth}{!}{%
\begin{tabular}{@{}lll@{}}
\toprule
\textbf{Role} & \textbf{Checkpoint} & \textbf{Revision} \\
\midrule
\rowcolor{ourrow}Planner (main) & Qwen/Qwen3-VL-8B-Instruct & 0c351dd0 \\
Planner (scale) & Qwen/Qwen3-VL-2B-Instruct & 89644892 \\
Planner (scale) & Qwen/Qwen3-VL-4B-Instruct & ebb281ec \\
Planner (scale) & Qwen/Qwen3-VL-32B-Instruct-FP8 & 4bf2c2f3 \\
Planner (family) & OpenGVLab/InternVL3\_5-8B & 9bb6a56a \\
\midrule
Policy, LIBERO & $\pi_{0.5}$ (openpi, pi05\_libero) & local \\
Policy, LIBERO & HuggingFaceVLA/smolvla\_libero & 6721902b \\
Policy, LIBERO & nvidia/GR00T-N1.6-3B & d0814e7e \\
Policy, LIBERO & nvidia/Cosmos-Policy-LIBERO-Predict2-2B & cb689ec0 \\
Policy, LIBERO & robbyant/lingbot-va-posttrain-libero-long & 0e89d1e7 \\
Policy, CALVIN & GR-1 (snapshot\_ABC) & local \\
Policy, RoboMME & Yinpei/mme\_vla\_suite (symbolic-simple-subgoal) & 5db4d53d \\
\midrule
Detector & IDEA-Research/grounding-dino-tiny & a2bb814d \\
Tracker & facebook/sam2.1-hiera-large & 665f8e2a \\
Pose & FoundationPose & local \\
Image-change trigger & openai/clip-vit-large-patch14 & 32bd6428 \\
\bottomrule
\end{tabular}}
\end{table}

\noindent\textbf{Planner prompts.}\hspace{0.5em}The baseline and \ours share the same prompt and differ only in when it is sent. On LIBERO and CALVIN, the planner determines whether the current subgoal is completed, as shown in Prompt~1.

\begin{promptbox}{algtrig}{Prompt 1\quad Success detection on LIBERO and CALVIN}
\role{algtrig}{SYSTEM}You monitor a robot arm that executes a fixed, ordered list of short manipulation instructions. You decide whether the instruction currently being executed has been completed.
\tcbline
\role{algtrig}{USER}Task: push the plate to the front of the stove, then put the bowl on top of the cabinet, then put the wine bottle on the rack, then open the middle drawer of the cabinet\\[1pt]
Subgoals, to be done in this order:\\
\hspace*{0.8em}1.~push the plate to the front of the stove\quad 2.~put the bowl on top of the cabinet\\
\hspace*{0.8em}3.~put the wine bottle on the rack\quad 4.~open the middle drawer of the cabinet\\[1pt]
Current subgoal: 1. push the plate to the front of the stove (being executed for 0.0 s).\\
Current camera image(s): \imgchip\\[1pt]
Is the current subgoal ``push the plate to the front of the stove'' completed? \textbf{Answer with only yes or no.}
\end{promptbox}

\noindent On RoboMME, the planner selects the next instruction from a menu, as shown in Prompt~2. \ours further provides the episodic memory and the number of steps on the current instruction as a state report, highlighted in green.

\begin{promptbox}{algmem}{Prompt 2\quad Subgoal selection with memory on RoboMME}
\role{algmem}{SYSTEM}You are the high-level planner of a robot arm. The robot can execute exactly one short manipulation instruction at a time from a fixed menu. You choose which menu item it should do now.
\tcbline
\role{algmem}{USER}Task: \slot{algmem}{goal of the episode}\\[1pt]
Menu of instructions (in the intended order):\\
\hspace*{0.8em}1.~\slot{algmem}{instruction 1}\quad\dots\quad K.~\slot{algmem}{instruction K}\quad K+1.~all done\\[1pt]
Instruction being executed now: \slot{algmem}{index and instruction} (for \slot{algmem}{seconds} s).\\
\colorbox{algmem!14!white}{\parbox{\dimexpr\linewidth-2\fboxsep}{\textbf{State tracker report:} \slot{algmem}{memory text} Steps on the current instruction: \slot{algmem}{N}.}}\\[1pt]
Current camera image(s): \imgchip\\[1pt]
Which menu item should the robot do now? \textbf{Answer with only its number (1 to K+1).}
\end{promptbox}

\noindent The memory text lists the predicate events in a fixed order, for example \textcolor{algmem!80!black}{\sffamily\small touched(red cube): 1 grasps
, last release; touched(button): pressed 1 times
; counters: grasp 1, release 1, press 1.} Every event appends at most a few tens of bytes.

\begin{figure*}[t]
\centering
\includegraphics[width=\textwidth]{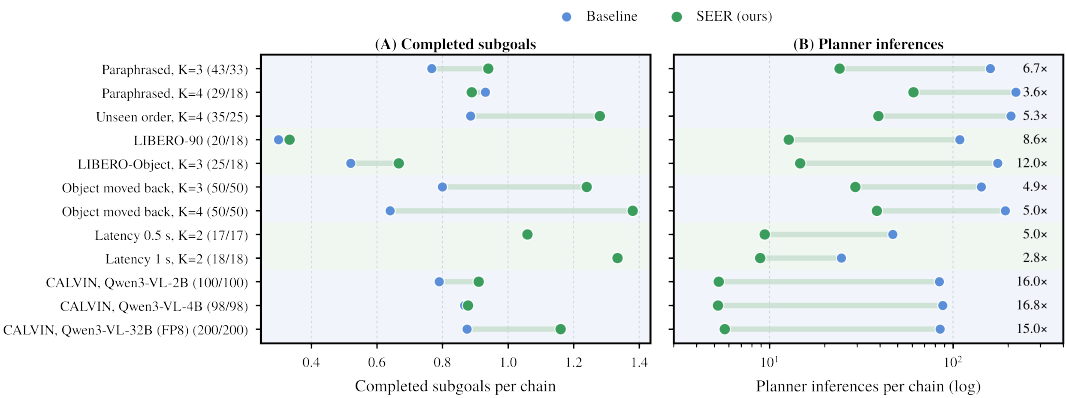}
\vspace{-14pt}
\caption{\textbf{\ours completes as many or more subgoals with far fewer planner inferences across new instructions, scenes, disturbances, latency and planners.} LIBERO chains are evaluated with $\pi_{0.5}$ and Qwen3-VL-8B unless another planner is named, and CALVIN chains use GR-1 as the policy. The numbers in parentheses denote the chains of the baseline and \ours. (B) The ratio of planner inferences is listed on the right.}
\label{fig:s-general}
\end{figure*}
\begin{table}[h]
\centering\footnotesize
\setlength{\heavyrulewidth}{1.1pt}\setlength{\lightrulewidth}{0.4pt}\setlength{\tabcolsep}{3.5pt}
\caption{\textbf{\ours raises or keeps the success rate with other planners and in driving.} $n$: episodes of the baseline / \ours. Planner inferences per episode are given for MetaDrive.}
\label{tab:s-general}
\vspace{-6pt}
\begin{tabular}{@{}lccc@{}}
\toprule
\textbf{Setting} & $n$ & \textbf{Baseline} & \textbf{\ours} \\
\midrule
RoboMME, Qwen3-VL-2B & 97 / 79 & 5.2\% & \cellcolor{ourrow}8.9\% \\
RoboMME, Qwen3-VL-32B (FP8) & 80 / 80 & 2.5\% & \cellcolor{ourrow}15.0\% \\
\midrule
MetaDrive, map 1, success & 40 / 40 & 35.0\% & \cellcolor{ourrow}35.0\% \\
MetaDrive, map 1, inferences & 40 / 40 & 75.8 & \cellcolor{ourrow}19.3 \\
MetaDrive, map 2, inferences & 40 / 40 & 97.2 & \cellcolor{ourrow}23.7 \\
\bottomrule
\end{tabular}
\end{table}

\section{Additional Qualitative Results}
\label{app:qual}
We show paired episodes in which the outcomes of the baseline and \ours differ in Figures~\ref{fig:s-gallery-libero} and~\ref{fig:s-gallery-robomme}. The episodes are selected by a fixed rule, namely the first 8 such episodes of each benchmark. Among them, \ours succeeds in 6 on LIBERO and 7 on RoboMME, and four of them are displayed for each benchmark.

\section{Visualization of the Components}
\label{app:inside}
To further understand \ours, we visualize how each of its components acts within an episode. All runs use the frozen Qwen3-VL-8B planner and the settings of the main paper.

\subsection{Event Trigger}
\label{app:inside-trigger}
We first follow the LIBERO chain of Figure~\ref{fig:qual} step by step. As shown in Figure~\ref{fig:s-timeline}, the baseline queries the planner after every chunk and switches to the second subgoal before the first is completed. By contrast, \ours queries the planner only at events and switches only after completion. We further analyze which event triggers each query. As shown in Figure~\ref{fig:s-triggers}(A), most queries are caused by the revert term $R_t$ on LIBERO, by the timeout $O_t$ on CALVIN and by the goal predicate $G_t$ on RoboMME. Moreover, $G_t$ most often fires within 5 steps of the completion marked by the simulator, with a median delay of 2 to 4 steps over three seeds, as shown in Figure~\ref{fig:s-triggers}B.

\subsection{Episodic Memory}
We next compare the prompt cost of three planner contexts: the episodic memory of \ours, the full history and the current image only. As shown in Figure~\ref{fig:s-tokens}, the full history grows with every query, and the current image alone repeats a full prompt at every chunk. In contrast, the memory adds only a few bytes per event, so \ours requires the fewest tokens in every episode.

\noindent\textbf{Counting probe.}\hspace{0.5em}
\label{app:res-memory}
For the offline probe of Section~\ref{sec:exp-mem}, the final frame of each PickXtimes and BinFill episode (40 per task) is presented to the planner, which is asked how many repetitions are completed. Each frame is queried twice, first with the memory text and then without it. The answers are compared with the count recorded by the simulator. With the memory, the planner reports the correct count in 5 of 40 PickXtimes and 8 of 40 BinFill episodes. Without the memory, no count is correct.

\subsection{Safety Filter}
\label{app:inside-safety}
We finally examine the safety filter on the 50 keep-out episodes. As shown in Figure~\ref{fig:s-safety}(A), the fraction of violating chunks stays below 0.3\% at every target $\alpha$, whereas the baseline violates the region in 7.7\% of its chunks. Figure~\ref{fig:s-safety}(B) further shows the deviation ratios of the 36 held-out calibration episodes, from which the conformal quantile $\hat q$ is selected. A smaller $\alpha$ selects a higher rank and thus a wider margin. Figure~\ref{fig:s-kodist} shows the closest distance of every episode and the decisions of the filter.

\section{Additional Generalization Results}
\label{app:general}
To further assess the applicability of \ours, we test it under paraphrased instructions, unseen task orders, new scenes, disturbances, planner latency and other planner sizes. Each setting pairs the baseline and \ours on the same chains and seeds. In a disturbance chain, the object of a completed subgoal is moved at a random step. In a latency chain, every planner call takes a fixed time during which the policy keeps its current subgoal. Figure~\ref{fig:s-general} shows that \ours completes as many or more subgoals in 11 of 12 settings with 2.8 to 16.8$\times$ fewer planner inferences. Table~\ref{tab:s-general} reports the settings measured by success rate. On RoboMME \ours raises success with both the smaller and the larger planner, and in MetaDrive, it keeps the success rate with 4$\times$ fewer planner inferences.

\FloatBarrier

\end{document}